# PharmkGPT: A KG-Enhanced RAG Framework for Reliable Biomedical Question Answering in Alzheimer’s and Delirium

**Authors**

Zhangming Niu[1,3,4]✉, Li Fu[1], Xianglu Xiao[1,2,3], Wenfan Wu[1,5,6], Shenglong Deng[1,2,3], Ruixue Ai[7], Xiaofeng Wang[1], Xinyue Zhang[2], Jieen Deng[3], Nan Yang[2], Yingying Fang[2], Lingkang Kong[1], Yehani Wedatilake[9,10], Geir Selbaek[8,9,10], Leiv Otto Watne[9,10], David C. Rubinsztein[11,12], Evandro Fei Fang[7,8]✉, Guang Yang[2,4,13,14]✉

**Affiliations**

[1]MindRank AI, Hangzhou, Zhejiang, China

[2]Bioengineering Department and Imperial-X, Imperial College London, London W12 7SL, UK

[3]AI Research Center, MindRank Technologies Ltd., Manchester M11 2WJ, UK

[4]National Heart and Lung Institute, Imperial College London, London SW7 2AZ, UK

[5]Department of Bioinformatics and Systems Biology, College of Life Sciences and Technology, Huazhong University of Science and Technology, Wuhan 430000, China

[6]Guangzhou National Laboratory, Guangzhou 510005, China

[7]Department of Clinical Molecular Biology, University of Oslo and Akershus University Hospital, Lørenskog 1478, Norway

[8]The Norwegian Centre on Healthy Ageing (NO-Age) and the Norwegian National Anti-Alzheimer’s (NO-AD) Networks, Oslo 1478, Norway

[9]Department of Geriatric Medicine, Akershus University Hospital, Lørenskog 1478, Norway

[10]Institute of Clinical Medicine, Campus Ahus, University of Oslo, Oslo 1478, Norway

[11]Cambridge Institute for Medical Research (CIMR), University of Cambridge, Cambridge CB2 0XY, UK

[12]UK Dementia Research Institute, Cambridge Institute for Medical Research (CIMR), University of Cambridge, Cambridge CB2 0XY, UK

[13]Cardiovascular Research Centre, Royal Brompton Hospital, London SW3 6NP, UK

[14]School of Biomedical Engineering & Imaging Sciences, King's College London, London WC2R 2LS, UK

✉ **Correspondence to:**
Zhangming Niu (zhangming@mindrank.ai), Evandro Fei Fang (e.f.fang@medisin.uio.no) and Guang Yang (g.yang@imperial.ac.uk)

## Abstract

Large language models (LLMs) show promise for biomedical discovery but can generate plausible yet factually incorrect outputs, limiting their use in evidence-intensive biomedical research. Here, we develop PharmkGPT, a knowledge graph (KG)-enhanced retrieval-augmented generation (RAG) framework for complex disease research. We validate PharmkGPT using Alzheimer's disease and delirium, conditions with overlapping clinical presentations but distinct pathological mechanisms that require synthesis of fragmented biomedical literature. We constructed domain-specific KGs from 284,698 PubMed abstracts, comprising 61,356 entities and 1,424,760 relationships, and an expert-reviewed benchmark of 1,045 questions spanning five biological domains. On a curated retrieval corpus of 5,059 abstracts, PharmkGPT achieved 95.62% accuracy, exceeding the strongest evaluated RAG baseline, HippoRAG2 (88.38%), by 7.23 percentage points and the best locally deployed LLM, Gemma3-27B (81.91%), by 13.70 percentage points. Exact-source Recall@10 reached 97.13%. On the independently developed PubMedQA PQA-L subset, PharmkGPT-retrieved evidence increased accuracy from 14.4% under closed-book generation to 54.0% using the same generator, with exact-source Recall@10 of 88.2%. A candidate-gene case study illustrated literature-supported evidence synthesis from proteomics-derived gene lists. These results support PharmkGPT as an evidence-grounded framework for biomedical literature exploration and question answering.

# Introduction

Large language models (LLMs) have revolutionized biomedical text understanding, enabling applications in clinical decision support, electronic health record generation, and medical question-answering[1–9]. However, their use in evidence-intensive biomedical research remains limited by factual inconsistencies and hallucinations—outputs that are fluent and plausible but unsupported or incorrect[10–12]. Such errors are particularly problematic when scientific conclusions require precise, traceable and verifiable evidence. For instance, when asked "What is the target of Donepezil?", a model might alternate between the correct answer ("acetylcholinesterase") and an incorrect one ("NMDA receptor"), even with identical prompts. This inconsistency severely undermines the model's credibility and restricts its safe application in both biomedical research and clinical practice.

To mitigate hallucinations and improve factual consistency, retrieval-augmented generation (RAG) has emerged as a promising approach that combines external knowledge retrieval with language generation[13–15]. By anchoring model outputs to retrieved literature, RAG enhances the factual accuracy of LLMs without requiring parameter fine-tuning[16–18]. However, retrieval based primarily on lexical or semantic similarity may miss biological relationships distributed across multiple entities and documents. Biomedical knowledge graphs (KGs) provide a complementary representation in which genes, proteins, diseases, chemicals and pathways can be explicitly connected through structured relationships[19–21]. Recent graph-based RAG frameworks, including GraphRAG, HippoRAG 2, LightRAG and KG2RAG, leverage graph structure for knowledge retrieval[22–27]. However, the incremental benefits of biomedical-specific entity normalization, structured relationship representation and provenance-aware evidence retrieval beyond conventional semantic retrieval and reranking remain insufficiently characterized.

To investigate these contributions, we present PharmkGPT, a KG-enhanced RAG framework that deeply integrates structured biomedical KGs with retrieval-augmented generation to support mechanism-oriented, interpretable response generation (Fig. 1). Unlike traditional RAG systems, PharmkGPT's workflow is guided by KG structure. The system first identifies initial seed entities by computing semantic similarity between natural language questions and graph entities. It then performs neighbourhood expansion on the KG to construct semantically relevant subgraphs, applies graph-based filtering and semantic reranking to prioritize source-linked evidence, and finally uses the selected literature as context for answer generation.

To systematically evaluate this framework's utility in fundamental biomedical research, we focus on Alzheimer's disease (AD) and delirium—conditions that exemplify the computational challenges facing biomedical AI systems. These diseases are clinically difficult to distinguish due to overlapping cognitive symptoms yet require fundamentally different therapeutic interventions. AD and delirium are frequent causes of cognitive impairment among older adults and can occur independently or concurrently. Multiple clinical studies report significantly elevated delirium risk among AD patients, with hospital incidence rates ranging from 22–89% depending on diagnostic criteria and care settings[28]. Beyond high incidence, delirium appears to markedly accelerate cognitive decline in AD patients. For example, in a prospective cohort of 408 individuals with AD, delirium onset precipitated nearly triple the rate of cognitive decline, with annual Information-Memory-Concentration (IMC) subtest scores deteriorating at a rate approximately threefold higher than those who remained delirium-free ($p < 0.01$)[29].

These findings suggest that delirium is not merely a frequent comorbidity in AD but may act through distinct biological pathways involving neuroinflammatory cascades, neurotransmitter imbalances, and oxidative stress to exacerbate neurodegeneration[30–32], underscoring the need to distinguish these mechanistically distinct disease processes. This hypothesis is supported by neuroimaging evidence showing that patients with delirium exhibit cerebral hypometabolism in regions such as the posterior cingulate cortex[33]—alterations that closely mirror metabolic signatures characteristic of early-stage AD[34,35]. Together, these findings support the notion that delirium may not simply be a transient complication but a pathophysiologically significant event contributing to AD progression trajectory.

Effective research into AD and delirium increasingly demands integration of expert knowledge across disciplines and synthesis of vast, evolving biomedical literature. However, these diseases present unique computational challenges that traditional LLMs, and semantic RAG approaches may struggle to address: their overlapping clinical presentations mask distinct therapeutic requirements, while their shared yet divergent molecular mechanisms require integration and synthesis of fragmented and sometimes contradictory evidence across multiple biological scales. PharmkGPT facilitates this process by automatically extracting, linking, and generating mechanistic hypotheses from hundreds of thousands of scientific articles, thereby alleviating manual literature review burden and enhancing decision-making efficiency. By integrating structured KGs with RAG, PharmkGPT enables contextualized modelling of complex relationships among diseases, genes, and pathways—particularly valuable for conditions like AD and delirium where shared mechanisms exist but are difficult to detect through general-purpose language models trained without explicit biological structure.

We hypothesized that KG-enhanced RAG would significantly outperform traditional LLMs and conventional RAG approaches in biomedical question-answering accuracy and literature retrieval precision. We additionally examined whether PharmkGPT could support literature evidence synthesis for proteomics-derived candidate genes, facilitating the identification and interpretation of documented cross-disease associations. We evaluated the framework using an expert-reviewed benchmark of 1,045 questions spanning genetic, cellular, pathway, metabolic and clinical domains. To assess generalizability beyond this source-conditioned benchmark, we additionally evaluated PharmkGPT using the independently developed PubMedQA PQA-L benchmark, retrieval against the full 284,698-abstract corpus, blinded free-form question answering and an external gene–phenotype association benchmark derived from established biomedical knowledge bases. Finally, we applied PharmkGPT to literature synthesis for preselected proteomics-derived candidate genes.

Our results show that PharmkGPT achieves strong performance across evaluation metrics while providing a framework for biomedical literature exploration and evidence synthesis. The system not only serves as a powerful biomedical question-answering tool—made available to the research community at https://PharmkGPT.mindrank.ai —but also demonstrates a new research paradigm utilizing KG-enhanced RAG as “hypothesis synthesizers” to accelerate the transformation from massive data to scientific insights. This work provides new perspectives and tools for understanding complex disease interaction mechanisms such as those between AD and delirium.

# Results

## Knowledge Graph Construction and Characterization

To construct domain-specific biomedical KGs for AD and delirium, we automatically processed 284,698 PubMed abstracts, including 242,543 AD-related abstracts and 42,155 delirium-related abstracts. Annual publication counts for the two disease areas are shown in Fig. 2a, with AD-related publications substantially outnumbering delirium-related publications over the study period.

Through the automated processing of this extensive literature corpus, the constructed KGs collectively comprise 61,356 entities and 1,424,760 relationships. The quantitative distribution of major entity types and inter-entity relationships is shown in **Fig. 2b,d**. Among all identified entity types, gene entities emerged as the most frequently extracted category, followed by chemical entities. The most frequently represented relation labels included associated with, affects, causes, treats, and inhibits (**Fig. 2c**), providing typed connectivity for subsequent graph-guided retrieval. PubTator3 Gene, Disease, and Chemical annotations were incorporated as an additional entity source and used for identifier-based normalization; detailed provenance and normalization coverage are reported in **Supplementary Table 15 and 16**. In a human-adjudicated sample of 100 entity candidates and 100 relationship candidates, candidate-level correctness was 95.0% for named entities and 72.0% for relationship semantics; the most frequent relation errors involved unsupported direct pairwise links and incorrect direction or polarity (**Supplementary Tables 6–8**).

We next examined the most frequently represented gene and pathway entities in the AD and delirium KGs (**Supplementary Fig. 1a–d**). The AD KG contained recurrent disease-associated genes including APP, MAPT and APOE, together with pathways related to oxidative stress, autophagy and inflammatory signalling[30,35–41]. The delirium KG similarly contained inflammation-associated genes including CRP, IL6 and TNF, and pathways related to oxidative stress, cholinergic signalling and systemic inflammation[42–47]. These distributions were broadly consistent with established biological themes in the corresponding literature.

Several genes and pathways were represented in both disease-specific KGs, including APP, MAPT, APOE, oxidative stress and glucose metabolism, consistent with previously reported neuroinflammatory, metabolic and oxidative-stress overlap between AD and delirium[34,48,49].

As an illustrative example of cross-document integration, Fig. 2e shows a source-linked subgraph connecting molecular entities relevant to AD and postoperative delirium, including TNF/TNF-α, CCL2/MCP-1, TLR4, and IL6/IL-6. This subgraph illustrates how relationships reported across independent publications can be integrated and visualized, without implying causal relationships or ranking evidential strength [50–52].

Together, these descriptive analyses show that the constructed KGs contain disease-associated entities and source-linked relationships across the AD and delirium literature, providing the structured knowledge representation used in the subsequent retrieval experiments.

## Question-answering Performance and External Validation

We evaluated PharmkGPT using an expert-reviewed benchmark of 1,045 biomedical questions spanning five domains: Clinical, Genetic, Cell, Pathway and Metabolism. Question development and validation procedures are detailed in Methods. We compared PharmkGPT with five locally deployed language models (Qwen3-32B, DeepSeek-R1-32B, Gemma3-27B, LLaMA3-8B and LLaMA2-13B) and three RAG systems (SemanticRAG, LightRAG and HippoRAG2), using matched datasets and generation settings where applicable.

On the curated 5,059-abstract corpus, PharmkGPT demonstrated the highest overall response accuracy among the evaluated systems (**Fig. 3, Supplementary Table 1**), with a five-run mean accuracy of 95.62%. Two-sided paired t-tests on per-question mean correctness across five runs, with Holm correction, showed that PharmkGPT significantly outperformed all eight baselines on the overall benchmark (all adjusted $P < 0.0001$). Notably, PharmkGPT surpassed the strongest RAG baseline (HippoRAG2: 88.38%) and substantially exceeded the best locally deployed LLM (Gemma3-27B: 81.91%). Relative to HippoRAG2, this corresponded to an absolute accuracy improvement of 7.23 percentage points (95% bootstrap CI, 5.51–9.00 percentage points).

PharmkGPT also showed a lower benchmark answer error rate than the evaluated comparators. PharmkGPT reduced the overall error rate to 4.38%**,** compared with 18.09% for the best locally deployed LLM and 11.62% for the strongest RAG baseline. Relative to HippoRAG2, this corresponds to a 62.27% reduction in benchmark answer error. These error rates reflect performance on the source-conditioned multiple-choice benchmark and should not be interpreted as direct measurements of hallucination frequency or clinical safety. To illustrate this, **Supplementary Tables 2 and 3** present representative cases from each domain, including examples of response correctness and associated evidence retrieval.

PharmkGPT had the highest mean accuracy across all five benchmark domains, although the magnitude of the advantage varied (Fig. 3, Supplementary Table 1). In the Genetic domain, PharmkGPT achieved 89.31% accuracy compared with 84.62% for HippoRAG2 and 84.94% for SemanticRAG. However, neither comparison remained statistically significant after Holm correction (adjusted $P = 0.0571$ for both).

On the independently developed expert-labelled PubMedQA PQA-L subset, closed-book generation achieved 14.4% accuracy, whereas providing the Top-10 articles retrieved by PharmkGPT increased accuracy to 54.0%, compared with 50.6% for a non-KG semantic retrieval and reranking baseline. Accuracy using the PubMedQA gold context was 64.4% (Supplementary Table 10). Thus, PharmkGPT-retrieved evidence improved accuracy by 39.6 percentage points relative to closed-book generation. The 3.4-percentage-point improvement over the non-KG baseline was nominally statistically significant (two-sided exact McNemar $P = 0.0259$, unadjusted).

In a blinded 100-question free-form evidence-grounded QA experiment, Full KG achieved a higher mean correctness score than the component-disabled Vanilla configuration (1.715 versus 1.570 out of 2; difference, +0.145; 95% CI, +0.050 to +0.250; Holm-adjusted $P < 0.05$; Supplementary Table 12). Mean evidence-support scores were also numerically higher (1.705 versus 1.575; difference, +0.130; 95% CI, +0.035 to +0.240), although this comparison was not statistically significant after Holm correction (adjusted $P = 0.0695$). In an 80-question sensitivity subset excluding the 20 selected cases, mean correctness scores were identical between Full KG and Vanilla (1.8125 versus 1.8125; paired mean difference, 0.0000; 95% CI, −0.0375 to 0.0375; two-sided $P = 1.000$), indicating no detectable difference in answer correctness in this sensitivity subset. Mean evidence-support scores were also similar (1.8125 versus 1.8250; paired mean difference, −0.0125; 95% CI, −0.0563 to 0.0250; two-sided $P = 0.781$; Supplementary Table 12).

In a complementary 30-item external association benchmark derived from ClinVar, PanelApp and HPO, Full KG achieved 53.3% accuracy compared with 36.7% for both Vanilla retrieval and the no-retrieval LLM, although neither paired difference was statistically significant (Supplementary Table 17). Given the small sample, this analysis was interpreted as an external association-classification stress test rather than gene-ranking validation.

Additional closed-book evaluation of recent frontier models yielded accuracies of 82.68% for GPT-5.2 and 85.84% for Gemini 3.1 Pro Preview (Supplementary Table 13). Because neither model received retrieved evidence, these results were not treated as matched RAG-to-RAG comparisons.

Together, these complementary evaluations extend the response assessment beyond the original source-conditioned multiple-choice benchmark. The results support improved evidence-grounded question answering under the evaluated settings but do not establish a general reduction in hallucination frequency or clinical reliability.

## Retrieval Quality Evaluation

We evaluated retrieval using exact-source Recall@K, defined as the proportion of queries for which the designated benchmark source PMID was recovered within the Top-K retrieved documents. This metric evaluates recovery of the article from which each benchmark question was constructed and does not count alternative publications that may support the same answer, including potentially conflicting or inconclusive evidence. We benchmarked PharmkGPT against three established RAG baselines: SemanticRAG, LightRAG, and HippoRAG 2 (**Fig. 4)**.

PharmkGPT demonstrated exceptional overall retrieval performance, achieving a Top-10 exact-source hit rate of 97.13%, with Recall@1 and Recall@5 of 90.14% and 96.56%, respectively, and an MRR@10 of 0.9274 (Supplementary Table 4). For comparison, Recall@10 was 91.73% for HippoRAG2, 84.34% for LightRAG and 80.74% for SemanticRAG (Fig. 4).

Component ablation showed that reranking had the largest effect on exact-source ranking: removing the reranker reduced Recall@1 from 90.14% to 71.20% and Recall@10 from 97.13% to 94.07% (Supplementary Table 4). Semantic-only retrieval with the same reranker achieved Recall@10 of 95.98%, indicating a smaller additional benefit from KG-guided processing. Removal of PubTator-linked entities reduced Recall@10 to 95.69%, whereas disabling graph filtering changed the final Top-10 PMID sets for 775 questions and reduced answer accuracy by 4.02 percentage points in the separate component-perturbation analysis, despite having little effect on exact-source Recall@K. Entity weighting, n-gram overlap edges and MST filtering showed limited or no measurable contribution, while MST filtering produced no observable changes in the final retrieved PMID sets or answer correctness under this benchmark.

To broaden comparison with general-purpose KG-RAG frameworks, we additionally evaluated the official Microsoft GraphRAG implementation and a generic iText2KG + KG2RAG pipeline without PharmkGPT-specific biomedical customization (Supplementary Table 14). Microsoft GraphRAG achieved Recall@1, Recall@5 and Recall@10 of 21.63%, 35.69% and 42.78%, respectively. The generic iText2KG + KG2RAG configuration achieved 73.01%, 90.14% and 92.82%, compared with 90.14%, 96.56% and 97.13% for PharmkGPT. These differences reflect the combined effect of the PharmkGPT-specific biomedical configuration rather than any individual component.

We next evaluated retrieval robustness in a paired corpus-scale experiment using matched retrieval settings for the curated 5,059-abstract and full 284,698-abstract corpora (Supplementary Table 11). Exact-source Recall@10 decreased from 97.13% on the curated corpus to 84.78% on the full corpus (−12.34 percentage points; unadjusted $P < 0.01$; Holm-adjusted $P < 0.05$ across the three Recall@K comparisons), while MRR@10 decreased from 0.9274 to 0.7897 (difference, −0.1377; 95% CI, −0.1575 to −0.1186). Thus, the designated benchmark source remained within the Top 10 for 84.78% of queries when the search space was expanded by more than 50-fold. This comparison assessed retrieval performance only; end-to-end answer accuracy on the 1,045-question benchmark was not evaluated using the full corpus.

Analysis of retrieval score distributions revealed clear separation between gold-standard and non-gold documents **(Supplementary Fig. 2**). PharmkGPT demonstrated significantly higher retrieval scores for gold-standard documents compared to non-gold documents (two-sided Mann–Whitney U test, unadjusted $p < 0.01$; Supplementary Fig. 2). Across Top-1 to Top-10 ranking positions, PharmkGPT maintained consistently higher retrieval scores with reduced variance, consistent with more stable ranking of the benchmark source documents.

These findings highlight the complementary contributions of reranking and KG-guided processing, with graph-based evidence selection providing additional benefits for downstream answer generation beyond exact-source retrieval. Controlled ablations indicate complementary contributions from reranking, KG-guided retrieval, biomedical entity representation and graph-based evidence filtering, while the full-corpus experiment identifies evidence ranking at literature scale as an important remaining limitation.

## Knowledge Graph Composition and Biomedical Entity Provenance

To characterize differences in domain-specific knowledge representation across KG construction approaches, we conducted a systematic analysis of biomedical entities and relationships extracted from our 5,059-document benchmark corpus. PharmkGPT combined LLM-based entity extraction with PubTator3-based biomedical entity normalization and supplementation. Relation types were generated from the source text rather than selected from a predefined ontology, with semantically redundant relation labels consolidated during post-processing.

Entity composition analysis revealed substantial differences in KG construction approaches (**Fig. 5**). PharmkGPT extracted 19,330 biomedically relevant entities with representation across multiple biological entity types: chemicals (25.0%), diseases (20.6%), genes (20.1%), proteins (2.6%), and pathways (1.9%). HippoRAG 2 identified a larger total entity count (62,524), whereas LightRAG identified 31,663 entities, reflecting differences in the entity extraction and representation schemes used by the three systems. Because each framework used its native KG construction pipeline, these entity counts characterize the resulting KGs and should not be interpreted as an isolated comparison of retrieval mechanisms.

We further quantified biomedical entity provenance in PharmkGPT. Among 50,605 document–entity occurrences retained in the connected evaluation KG, 47,188 (93.25%) could be linked to a same-abstract PubTator annotation and 44,289 (87.52%) carried a valid standardized biomedical identifier. The final graph comprised 24,223 PubTator-only, 22,965 shared LLM–PubTator, 1,514 LLM-only and 1,903 unresolved occurrences (Supplementary Tables 15 and 16).

Relational network analysis demonstrated PharmkGPT's capacity to capture diverse types of biomedical relationship (**Table 1**). PharmkGPT identified 103,315 relationships spanning multiple biologically relevant categories, including gene-disease associations (13,660), disease-disease comorbidities (13,051), chemical-disease therapeutic relationships (13,182), and gene-gene regulatory networks (6,530). HippoRAG2 and LightRAG produced 97,472 and 38,041 total relations, respectively, with substantially different distributions across mapped relation categories. Because the systems differ in entity extraction, relation definitions, normalization and schema construction, individual relation counts should not be interpreted as direct measures of KG quality or retrieval capability.

Together, these analyses characterize differences in entity representation, provenance and relation schemas across the three KG-construction pipelines. These compositional comparisons are descriptive and do not isolate the contribution of individual KG features to downstream performance; controlled component ablations provide the primary evidence for such effects.

## Literature-supported Hypothesis Generation for Candidate Genes

To accelerate knowledge discovery and improve the efficiency of biological data interpretation, this qualitative case study demonstrates how bioinformaticians and biologists can utilize PharmkGPT in their daily work to bridge the gap between large-scale experimental data and literature-supported biological hypotheses. Following a proteomics or genomics analysis, researchers often face a bottleneck, with results yielding hundreds of significant genes. Manually investigating the literature for each gene can be time-consuming. This study uses a targeted list of candidate genes from a previous proteomics study on patients with delirium and AD to show how literature retrieval and evidence synthesis can be organized using PharmkGPT. The primary goal is to systematically explore and contextualize the role of each gene by analysing its context within the vast body of biomedical literature, enabling researchers to leverage existing AD knowledge to support exploratory investigation of candidate genes in delirium—and, by extension, in other less-characterized disease settings. The PharmkGPT analysis results are visualized in **Fig. 6**, where different colours summarize direct and indirect literature associations identified for the candidate genes.

The platform identified distinct patterns of literature support across the candidate genes. TREM2 and SEMA4D were co-mentioned in retrieved literature for both delirium and AD, whereas B2M showed AD-associated evidence but no corresponding delirium evidence was identified in the retrieved literature (Fig. 6). Beyond these co-mentions, the deeper analysis provided additional literature context. To illustrate this evidence-synthesis process, consider the synthesized findings for several genes: For MMP14, the system found no studies directly linking it to delirium patients. However, it identified indirect evidence from multiple studies, noting that MMP14 levels are altered in conditions such as Cerebral Amyloid Angiopathy (CAA), which contributes to cognitive impairment[53,54]. These findings provide a potential indirect rationale for further investigation of MMP14 in delirium, particularly in the context of neurodegeneration, rather than establishing a direct association. In contrast, for a gene like TIMP2, the analysis found more proximal evidence relevant to cognitive decline and inflammatory processes. By synthesizing recent evidence, it identified TIMP2 as a key component of the Senescence-Associated Secretory Phenotype (SASP) released by senescent astrocytes[55]. The research links increased TIMP2 levels in these cells and in peripheral blood to cognitive decline, providing a literature-based rationale for investigating its potential relevance to delirium-associated inflammatory processes.

This workflow provides a structured approach for organizing evidence around experimentally derived candidate genes while preserving the distinction between direct and indirect literature support. Detailed evidence-classification criteria, retrieval procedures and supporting source records are provided in the Supplementary Information.

## Web-Based PharmkGPT Application

To showcase the capabilities of the PharmkGPT framework, we developed a web-based interface built on top of this framework to support interactive exploration. The application enables biomedical researchers to query questions related to delirium and AD and provides literature-grounded answers together with KG visualization and literature support. PharmkGPT’s interface is built using the Gradio Python framework[56]. The source code is publicly available fully open and available for local deployment at: https://github.com/Furi5/PharmkGPT.git. A hosted web interface is also available at https://PharmkGPT.mindrank.ai, allowing users to access the system without registration or local installation.

As shown in **Fig. 7**, PharmkGPT provides a conversational input interface through which users can submit queries related to delirium, AD, and associated biomedical entities such as genes, pathways, and clinical factors. The system not only generates literature-based answers relevant to the query, but also dynamically constructs and displays the corresponding subgraph within the KG, enabling users to inspect the relationships between entities and disease states. In addition to the KG visualization, PharmkGPT includes a literature support panel, which displays abstracts of cited studies. Each evidence item includes a direct PubMed link, enhancing source transparency and enabling users to trace and examine the original studies.

In summary, PharmkGPT provides a deployable research interface for exploring literature evidence related to delirium and AD. By integrating structured knowledge with traceable evidence, the interface supports inspection and interpretation of biomedical relationships identified across the retrieved literature.

## Discussion

The application of LLMs in biomedical domains faces fundamental challenges including factual inconsistencies, lack of domain specificity, and difficulties in cross-scale biological reasoning. Our research demonstrates that KG-enhanced RAG technology can mitigate some of these limitations by providing structured knowledge anchoring, domain-specific relationship modelling, and cross-scale biological reasoning capabilities. This capability is particularly relevant to biomedical literature exploration, where precise, up-to-date knowledge is essential for evidence-based interpretation and hypothesis generation.

In a comprehensive evaluation comprising 1,045 expert-curated questions, PharmkGPT achieved 95.62% accuracy (**Fig. 3**), substantially outperforming the best locally deployed LLM (Gemma3-27B: 81.91%) and the strongest RAG baseline (HippoRAG2: 88.38%). Relative to HippoRAG2, this corresponded to an absolute accuracy improvement of 7.23 percentage points (95% CI, 5.51–9.00 percentage points). This superior accuracy was observed across questions spanning multiple biomedical domains relevant to AD and delirium.

Importantly, the additional evaluations extend these findings beyond the internally constructed multiple-choice benchmark. On the expert-labelled PubMedQA PQA-L subset, providing PharmkGPT-retrieved evidence increased answer accuracy from 14.4% under closed-book generation to 54.0%, compared with 64.4% using the gold PubMedQA context. When the reference article was retrieved at rank 1, answer accuracy reached 63.94%, closely approaching the 64.09% obtained using gold context for the same questions. In the blinded free-form evaluation, the higher human-rated correctness score observed for Full KG in the 100-question set was not observed in the 80-question sensitivity subset, indicating sensitivity to question selection.

Beyond conventional semantic retrieval and reranking, KG-guided processing provided additional benefits through structured biomedical entity representation and graph-guided evidence selection. On the independent PubMedQA benchmark, Full PharmkGPT achieved significantly higher answer accuracy than the non-KG semantic retrieval and reranking baseline (54.0% versus 50.6%; two-sided exact McNemar $P = 0.0259$, unadjusted). This finding was further supported by the component ablation studies, which demonstrated that graph-based filtering influenced the composition of retrieved evidence and improved downstream answer correctness. Together, these results provide evidence that integrating biomedical knowledge graphs with semantic retrieval and reranking enhances evidence-grounded question answering, with benefits extending beyond exact-source retrieval performance alone. Although the external comparison involved different indexing representations, the findings support the effectiveness of the integrated KG-enhanced retrieval framework rather than isolating the contribution of graph structure alone.

These results suggest that evidence ranking, and source recovery remain important determinants of end-to-end performance and that the magnitude of the benefit is smaller in less constrained free-form answering than in the multiple-choice benchmark.

Previous studies in biomedical LLM applications have demonstrated limited quantitative performance in specialized domains, with most approaches focusing on either fine-tuning models on medical corpora or implementing generic RAG systems without structured knowledge representation. For instance, Xiong et al[14]. benchmarked RAG approaches on medical datasets, improving baseline accuracy from 61% to 70%, while Chen et al[57]. achieved 67.4-86.0% accuracy with fine-tuned biomedical LLMs requiring extensive pretraining. Even advanced models show persistent limitations: Singhal et al[8]. reported Med-PaLM achieving 67.6% accuracy on medical licensing exams, GPT-4 reached 86.7% but exhibited degradation on complex multi-entity reasoning, and Zhang et al[16]. demonstrated that Mixtral-7x8b and GPT-3.5-turbo correctly resolved conflicting biomedical information in only 78.8% and 71.8% of cases, respectively. Although these published results provide useful context, direct numerical comparison is limited by differences in datasets, tasks, and evaluation protocols. Within our own benchmark, PharmkGPT achieved 95.62% accuracy with a benchmark answer error rate of 4.38%, compared with 11.62% for HippoRAG2 and 18.09% for Gemma3-27B. Additional closed-book evaluation of recent frontier models yielded accuracies of 82.68% for GPT-5.2 and 85.84% for Gemini 3.1 Pro Preview, although these comparisons should not be interpreted as matched RAG-to-RAG evaluations because the models were not provided with retrieved evidence. These results support the benefit of evidence-grounded retrieval under the evaluated settings, while the benchmark error rate should not be interpreted as a direct measure of hallucination frequency or clinical safety.

A core methodological feature of PharmkGPT lies in its emphasis on high-fidelity, domain-specific knowledge representation. Entity normalization provides one mechanism for reducing ambiguity in biomedical retrieval. While HippoRAG2 extracts a larger quantity of entities (62,524 vs. 19,330 for PharmkGPT) as shown in **Fig. 5**, the systems use different native entity extraction, normalization, and graph-construction pipelines. These counts therefore characterize the resulting KGs rather than directly measuring KG quality or explaining downstream performance. This "quantity over quality" approach can lead to ambiguous retrievals; for instance, a query about the gene "CAT" (Catalase) might retrieve irrelevant documents related to the animal "cat" if the entity is not properly normalized. PharmkGPT addresses this through biomedical normalization and PubTator-linked entity representation. Among 50,605 entity occurrences retained in the final connected KG, 93.25% could be linked to a same-abstract PubTator annotation and 87.52% carried a valid standardized biomedical identifier.

Similarly, differences in relationship counts should be interpreted as differences in end-to-end KG representation rather than direct measures of retrieval quality. PharmkGPT identified 13,660 specific gene-disease associations, an order of magnitude more than the 1,092 found by HippoRAG2 models (**Table 1**), but the systems use different relation schemas and extraction procedures. More direct evidence for the contribution of individual components comes from the controlled ablation analyses. Reranking had the strongest effect on exact-source ranking, while KG-guided processing provided additional benefits through biomedical entity representation and graph-based evidence selection beyond the Semantic-only + Reranker control. Removal of PubTator-linked entities reduced Recall@10 from 97.13% to 95.69%, whereas graph filtering had a larger effect on the composition of retrieved evidence and downstream answer correctness than on exact-source Recall@K alone. These findings indicate that PharmkGPT's performance reflects complementary contributions from semantic reranking, KG-guided retrieval, biomedical entity representation, and graph-based evidence filtering, rather than a single dominant component. Although biomedical entity extraction showed high correctness, only 72% of sampled relationships were supported by their source abstracts, primarily due to unsupported entity pairs and incorrect relationship direction or polarity. Such errors may introduce spurious graph connections, affecting evidence retrieval and mechanistic interpretation. PharmkGPT generates answers from retrieved source abstracts rather than directly from KG relationships, limiting direct reliance on potentially erroneous edges without eliminating retrieval-mediated errors. Future improvements could incorporate explicit source-level relation verification, direction and polarity checks, and confidence-based filtering, with their effects on retrieval coverage and answer reliability requiring further evaluation.

In our KG analysis of AD and delirium, we found that the model captured well-established disease-associated genes (such as APP, MAPT, APOE) and inflammatory markers (such as CRP, IL6, TNF) (**Fig. 1)**. Notably, entity overlap between the two disease KGs highlights candidate shared biological processes, including oxidative stress and neuroinflammation. Such overlap does not itself establish shared pathophysiology but provides structured literature connections that can be investigated further. This indicates that structured knowledge can not only be used to answer known questions but also support exploration of potential connections between diseases and prioritize literature evidence for subsequent biological investigation.

Because the current KG was constructed from literature explicitly mentioning AD or delirium, potentially relevant studies that do not name either condition are outside its scope. This limitation is specific to the present disease-focused KG; general-purpose LLMs and semantic RAG systems operating over broader corpora are not inherently restricted by the same disease-keyword boundary. Furthermore, exact-source Recall@K measures recovery of the designated source PMID rather than the completeness or reliability of retrieved evidence, potentially underestimating methods that prioritize alternative relevant or conflicting sources. The abstract-based corpus also excludes evidence available only in full-text articles or curated databases. To further enhance the system's capability for biomedical discovery, we identify several areas for strategic development. While the current evaluations support improved evidence-grounded biomedical question answering, they do not establish clinical reliability. PharmkGPT has not been evaluated for clinical decision-making and should not be interpreted as a clinical decision-support system. The system's hypothesis generation capabilities can be expanded through cross-domain knowledge transfer and analogical reasoning modules to generate novel mechanistic hypotheses with associated confidence scores. Additionally, the challenge of maintaining temporal consistency as new literature emerges remains an important area for future development. The current implementation preserves source provenance and potentially conflicting relations but does not automatically resolve contradictory evidence; versioned graph structures and evidence-based conflict resolution therefore remain future directions. Furthermore, while our current implementation focuses on text-based knowledge, the modular architecture of PharmkGPT is designed to accommodate multimodal data integration including future integration of gene expression, single-cell sequencing, and imaging biomarkers through standardized bioinformatics pipelines. The decline in exact-source retrieval performance with increasing corpus size highlights a remaining scalability limitation, while the 95.62% answer accuracy observed on the curated corpus has not yet been demonstrated under full-corpus retrieval. The full-corpus experiment was specifically designed to assess retrieval robustness and scalability under corpus expansion, using the same questions, reference PMIDs and retrieval configurations; end-to-end answer generation at this corpus scale was not evaluated in the present study. These enhancements represent natural evolution points that will expand the system's utility from evidence-grounded knowledge retrieval to exploratory hypothesis generation.

KG-enhanced RAG provides a structured framework for biomedical literature exploration and hypothesis generation. As exemplified by our proteomics candidate gene case study (**Fig. 6**), this system can systematically organize literature evidence for preselected candidate genes. For instance, the system identified indirect evidence linking MMP14 to cognitive impairment through cerebral amyloid angiopathy-related literature, providing a rationale for further investigation rather than establishing a direct role in delirium. In summary, this work establishes a critical methodological bridge between vast biomedical literature and evidence-grounded biomedical research, thereby supporting the further development of KG-enhanced RAG for biomedical discovery.

## Methods

### Overview

This study developed PharmkGPT, a novel system designed to enhance biomedical question-answering through the synergistic use of a domain-specific KG and RAG (**Supplementary Fig. 3**). Our methodology encompasses four primary stages: (1) comprehensive literature collection and preprocessing to create a high-quality dataset of abstracts on delirium and AD; (2) construction of a detailed biomedical KG from these abstracts to capture complex entity relationships; (3) implementation of our KG-enhanced retrieval and generation pipeline, PharmkGPT, which leverages the structured knowledge to improve contextual relevance; and (4) rigorous evaluation of PharmkGPT's performance against multiple baselines using a newly constructed benchmark dataset. Additional external, free-form, corpus-scale, ablation, and knowledge-based evaluations are described in the Supplementary Information.

Central to our approach are two foundational computational frameworks that synergistically address the challenges of biomedical knowledge reasoning. A biomedical KG serves as a structured representation of domain expertise, where entities (nodes) represent core biomedical concepts including genes, diseases, proteins, chemicals, and biological pathways, while edges encode typed relationships that capture the complex interactions between these entities (e.g., "treats", "causes", "associated with",

"regulates"). This graph-based structure naturally reflects the interconnected nature of biological systems, enabling the representation of multi-scale relationships from molecular mechanisms to clinical phenotypes. Formally, a KG is defined as $G = \{(\mathrm{h}, \mathrm{r}, \mathrm{t}) \mid \mathrm{h}, \mathrm{t} \in \mathcal{E}, \mathrm{r} \in \mathcal{R}\}$, where $h$, $r$ and $t$ denote the head entity, relation, and tail entity respectively. For example, a knowledge triplet might be ("Donepezil", "treats", "Alzheimer's disease"), representing the therapeutic relationship between the drug Donepezil and the disease condition.

RAG is a hybrid framework that combines information retrieval with neural text generation to improve the factual accuracy of language model outputs. The core value of RAG lies in grounding generated responses in verifiable literature evidence that can be traced back to specific knowledge sources, thereby supporting evidence-grounded question-answering. The RAG pipeline consists of two primary components: (1) a retrieval module that identifies relevant documents or knowledge fragments from a corpus based on the input query, and (2) a generation module that synthesizes the retrieved information with the language model's parametric knowledge to produce contextually grounded responses. This integrated approach enables AI systems to access current, domain-specific information that extends beyond their original training data while supporting evidence-grounded generation. Our work extends and optimizes these established frameworks specifically for the biomedical domain through architectural enhancements and domain-specific optimizations.

## Dataset Collection and Quality Control

To construct a domain-specific biomedical KG focused on delirium and AD, a comprehensive literature search was performed using the PubMed database[58]. The search targeted the keywords “delirium” and “Alzheimer’s disease” within the title and abstract fields, covering publications from January 2000 to April 2025. This time range was selected to ensure the inclusion of both foundational studies and up-to-date biomedical findings across a 25-year span. Articles from peer-reviewed journals and research institutions across relevant biomedical disciplines were included in the search scope.

After initial retrieval, a total of 292,816 articles were obtained. To ensure data quality and eliminate irrelevant entries, a preprocessing pipeline was implemented. First, articles lacking abstract content or those that did not explicitly mention “Delirium,” or “Alzheimer’s disease” in their abstracts were excluded. This filtering step was applied to remove articles that were potentially unrelated to the core disease entities of interest. After filtration, 284,698 abstracts were retained for further analysis. Because the corpus was defined using explicit disease keywords, relevant literature that did not mention either condition was outside the scope of the current KG.

To enhance entity recognition accuracy during subsequent information extraction, a standardization step was performed. This involved the removal of irregular characters (e.g., @, $, &, {}, <>, []) that may interfere with natural language processing tasks. These preprocessing procedures were designed to reduce noise, avoid incomplete or spurious entity annotations, and facilitate high-quality KG construction in downstream tasks.

## LLMs powered Knowledge Graph Construction

Manual curation of KGs from biomedical literature is an extremely time-consuming and labour-intensive process, typically requiring domain experts to spend months or even years reading through thousands of papers to extract and organize relevant knowledge relationships. To address this, we employed LLMs to automatically parse and construct KGs, supporting scalable knowledge extraction. To support mechanistic reasoning across multi-omics biomedical literature, a domain-specific KG was constructed from PubMed abstracts related to delirium and AD. The construction pipeline was adapted from the publicly available iText2KG framework, and further extended to accommodate biomedical terminology and relational complexity specific to this domain[59]. In this process, entity and relation extraction was performed using the LLM “Gemma3-27B”[60], while semantic similarity computations for entity alignment employed the embedding model “nomic-embed-text:latest”. The process aims to systematically extract and consolidate biomedical entities and their relationships from text using a structured and standardized approach. The complete entity- and relation-extraction prompts are reproduced in Supplementary Table 5 and Supplementary Methods.

## Entity Recognition and Normalization

This initial stage focused on the comprehensive identification and normalization of biomedical entities from the abstract texts. It comprised the following sequential sub-steps:

### (a) Prompt-based Entity Extraction using LLMs

Candidate biomedical entities were extracted from abstract texts using Gemma3 27B through carefully designed prompts that specified extraction criteria and output formatting requirements. LLMs are transformer-based neural networks trained on massive text corpora that can understand and generate human-like text through learned language patterns. Moreover, LLMs have demonstrated strong performance in biomedical named entity recognition when appropriately prompted[61], leveraging pre-trained biomedical knowledge while using structured instructions to ensure systematic terminology extraction.

The extraction prompts covered six core biomedical entity categories (disease, protein, gene, pathway, metabolite, and chemical) and instructed the model to identify relevant entities within each category from the input abstract. The implementation also included auxiliary labels for region, biological process, cell type, variant, and regulation; the complete extraction schema is reproduced in Supplementary Table 5 and Supplementary Methods. Prompts were structured using LangChain's JSON parser[62] to ensure consistent output formatting and reduce variability in entity representation. This prompt-driven methodology enabled systematic extraction of biomedical terminology while minimizing extraction of irrelevant general language terms.

The prompting strategy incorporated several key elements: (1) clear category definitions with examples, (2) instructions to focus only on entities explicitly mentioned in the text, (3) standardized JSON output format specifications, and (4) explicit warnings against generating entities that are not present in the source material. This structured prompting approach harnessed the LLM's broad biomedical knowledge while maintaining strict adherence to textual evidence.

### (b) Source-text Validation and Filtering

Because LLMs may generate candidate entities that are not present in the input, an explicit source-text validation step was introduced. Entities generated by the LLM were validated by confirming their presence in the original abstract text. Any entities not directly substantiated by the source text were treated as unsupported candidates and subsequently filtered from the candidate set.

(c) Integration of PubTator3 Annotations

Subsequently, entity annotations provided by PubTator3[63] were incorporated into the entity extraction pipeline. PubTator3 enables the normalization of entity mentions to standardized biomedical terminologies. Specifically, gene mentions are mapped to NCBI Gene identifiers[64], chemicals are normalized via the NLM-Chem tagger to MeSH identifiers[65], and diseases are linked to MeSH terms using TaggerOne[66]. This integration both expanded the candidate entity set and supported identifier-based normalization. PubTator-derived Gene, Disease, and Chemical annotations were retained alongside LLM-derived candidates; provenance and normalization coverage in the evaluation KG are reported in Supplementary Tables 15 and 16.

(d) Entity Normalization and Alignment

The final step in entity processing aimed to reduce redundancy and enhance consistency by consolidating semantically similar or synonymous entity mentions into unified representations. This was achieved through two complementary operations:

I. Embedding-based Alignment: Candidate entities were converted to embeddings using nomic-embed-text:latest, with the normalized entity name and entity-type label used as inputs; sentence- or abstract-level context was not included. These representations were used to reconcile non-exact entity endpoints during relation extraction.

II. Terminology-based Unification: PubTator3 enables the normalization of entity mentions to standardized biomedical terminologies. PubTator identifiers were associated with candidate entities through name matching where available. After relation extraction, entities sharing the same valid identifier (e.g., NCBI Gene or MeSH ID) were grouped into a unified representation. Candidates without a matched PubTator identifier were not automatically discarded.

This comprehensive approach yielded a more consistent representation of biomedical entities for downstream KG construction.

## Relation Extraction

Semantic relations were extracted from each abstract using its normalized entity set as follows:

### (a) LLM-based Initial Relation Extraction

To extract semantic relationships, Gemma3-27B was employed to extract directed relations among the predefined entities based on evidence in the input abstract. The model was guided by structured prompts that constrained relation generation to the content of the original abstract and limited it strictly to the predefined entity set, with prompts specifying a standardized JSON output format to support further processing. Relation names were generated in an open-schema manner rather than selected from a single fixed relation ontology; the complete prompt is reproduced in Supplementary Table 5 and Supplementary Methods. Providing the complete set of intra-abstract entities enabled the model to identify complex interactions that might be ambiguous in isolated sentences but became interpretable within the broader abstract-level context. All entities appearing in the extracted relation triplets were re-validated using the source-text validation and filtering procedure described previously.

### (b) Relation Refinement

To construct a reliable and interpretable KG, the extracted relations were refined through an iterative procedure combining LLM-based extraction, strict adherence to the predefined entity set, and post-extraction validation. Entity pairs not initially connected were revisited with targeted prompts to recover potentially overlooked interactions. To ensure non-redundancy, relations sharing the same subject and object entities and exhibiting high semantic similarity in their relation labels, as measured by cosine similarity, were merged into single triplets. This consolidation process reduced duplication and enhanced the structural clarity of the graph.

After this process, we provide linkages between document and a specific KG, which can be given as:

$$G = \{(h, r, t, d) \mid d \in D\} \quad (1)$$

where $h$, $r$ and $t$ denote the head entity, relation, and tail entity, respectively; d denotes the document from which the triplets are derive; and $D$ denotes the document corpus. The resulting relation set, composed of validated and merged triplets, contributed to the final KG. This step was essential to prevent over-representation of repetitive patterns and to preserve the informativeness and usability of the graph for downstream mechanistic reasoning. Each retained triplet therefore remained linked to its source document, supporting traceability during retrieval and conflict inspection.

## Knowledge Graph Extraction Quality Assessment

Source-text validation verified the presence of extracted entity mentions but did not independently establish the semantic correctness of all extracted relationships. To directly assess extraction quality, 100 named-entity candidates and 100 relationship candidates from 100 abstracts were manually adjudicated across the five benchmark domains. Candidate-level entity correctness required consistency with the source abstract. Relationship-semantic correctness required source support for the specific entity pair; directional predicates additionally required support for the stated direction and polarity. Results, confidence intervals, and common error categories are reported in Supplementary Tables 6-8. Because the sample evaluated extracted candidates rather than exhaustively annotating every possible entity and relation, these outcomes are reported as candidate-level correctness rather than recall.

## KG-enhanced Retrieval-Augmented Generation

To enhance the biomedical relevance and contextual coherence of retrieved content for downstream generation, a KG-guided retrieval and postprocessing pipeline was implemented. Following the KG2RAG framework[25], this design incorporated entity-aware retrieval, structural expansion, and graph-based filtering with semantic reranking. The relative contributions of the major retrieval components were assessed in one-component ablation analyses (Supplementary Table 4).

### Semantic retrieval

Abstracts related to delirium and AD, along with their corresponding structured entity names, were indexed. During inference, embedding representations were generated for both the user query and all indexed items[15,67]. Semantic similarities between a user query and the indexed abstracts or entities can be measured as:

$$S = \{s(q, d) \mid d \in D \cup E\} \qquad (2)$$

where $s(q, d)$ represents the cosine similarity between the query and each candidate document or entity[68]. Additional weights were assigned to documents that contained entities with high semantic similarity to the query. The Top-k scoring items were selected as seed nodes for the subsequent graph-based expansion process.

## Graph-based expansion and filtering

Based on the Top-ranked documents retrieved in the previous step, a document-specific KG was constructed. In this graph, nodes represent biomedical entities extracted from the retrieved texts, and edges represent the semantic relations identified from the same source. For each seed document, an associated subgraph was extracted, consisting of all relevant subject–predicate–object triplets:

$$g_0 = \{(h, r, t, d) \mid d \in D_q\} \subseteq g. \quad (3)$$

A one-hop neighbourhood traversal was then performed using a Breadth-First Search (BFS) algorithm[69] to obtain an expanded subgraph:

$$g_q^1 = traverse(g, g_q^1, 1). \quad (4)$$

This one-hop expansion strategy was used in the primary retrieval pipeline. Separately, Neo4j graph operations also included one-hop relationship lookup and two- to three-hop path retrieval.

All document chunks associated with triplets in this expanded subgraph were retrieved and assigned composite scores based on both semantic similarity and topological proximity to the seed entities.

To further prioritize informative and non-redundant content, a multi-stage graph-based filtering strategy was applied. A multi-entity subgraph was constructed and decomposed into connected components. For each component, a maximum spanning tree (MST)[70] was computed as an auxiliary graph-sparsification step to retain a connected backbone while reducing redundant edges. In addition, weak co-occurrence edges were added between nodes exhibiting ≥90% character-level n-gram overlap with the user query, to recover semantically relevant but sparsely connected nodes.

Candidate context passages derived from each graph component were grouped into multiple sets. Each set was scored by a pretrained reranking model (FlagReranker) based on its textual similarity to the input query. The highest-ranked passages were selected as the final context for the generation module. In cases where the number of graph-derived passages was below a predefined threshold, additional content from the initial semantic retrieval was appended to meet the minimum input requirement.

All graph traversal, scoring, and reranking operations were implemented using the NetworkX[71] and PyTorch[72] libraries. The associated modules were deployed as custom postprocessors within the LlamaIndex framework[73]. The Top-k ranked documents, selected based on semantic relevance and structural coherence, were used as contextual input to the LLMs together with the user queries, for response generation. The final ranked context and user query were supplied to Gemma3-27B using the standardized answer prompt reproduced in Supplementary Table 5 and Supplementary Methods.

## Benchmark Dataset Construction

A benchmark of 1,045 questions was constructed from 1,041 distinct source PubMed abstracts related to AD or delirium; four source abstracts each supported two questions. Source-abstract screening, question-generation and expert-curation procedures are detailed in the Supplementary Methods. The finalized benchmark comprised 546 binary and 499 four-option questions across five biomedical domains. Semantically similar non-source abstracts were subsequently incorporated and deduplicated to generate a curated retrieval corpus of 5,059 unique abstracts, comprising 1,041 source abstracts and 4,018 non-source abstracts (Supplementary Data 1 and 2).

Questions were categorized into five knowledge areas: clinical, genetic, pathway, cell, and metabolism, enabling granular evaluation across biological and clinical dimensions. To ensure both efficiency and rigor, the benchmark questions were first generated in draft form using large language models. These questions were then independently reviewed, refined, and validated by three biomedical experts.

## Performance Metrics

To assess the effect of PharmkGPT implementation on factual accuracy of LLMs in biomedical domains, we focused on the system's ability to generate content that aligns with accurate, verifiable information from trustworthy sources. This is particularly important in evidence-intensive biomedical research, where precision and source traceability are fundamental requirements.

RAG systems achieve factual accuracy through two sequential stages: retrieving relevant documents and synthesizing correct responses from retrieved content. Since failure at either stage compromises overall performance, we employed two complementary metrics to evaluate both components: response accuracy (the system's ability to synthesize retrieved information into correct answers) and exact-source retrieval (the system's ability to recover the designated benchmark source document). This dual-metric approach allows the retrieval and answer-generation stages to be examined separately.

Response accuracy represents the percentage of correctly answered questions, calculated as:

$$Accuracy = (\frac{Number\ of\ Correct\ Answers}{Total\ Questions}) \times 100\% \quad (5)$$

where correct answers exactly match expert-validated ground truth responses.

Retrieval quality was assessed using exact-source Recall@K, measuring the proportion of queries for which the designated benchmark source document appeared within the top-K retrieved results:

$$Hit\ Rate@K = (\frac{Queries\ with\ Hits\ in\ Top-K}{Total\ Queries}) \times 100\% \quad (6)$$

where a hit occurred when the PMID of the source abstract from which the question was constructed appeared among the top-K retrieved documents. Alternative publications that could support the same answer were not counted as hits. This metric therefore measures recovery and ranking of the designated benchmark source rather than exhaustive retrieval of all scientifically relevant literature. Mean reciprocal rank within the top 10 (MRR@10) was additionally calculated, assigning a value of zero when the designated source was absent from the top 10.

As illustrated in **Fig 8**, the evaluation process examines both dimensions simultaneously. For a representative question about IL6ST methylation patterns in delirium, PharmkGPT correctly identifies the answer (Option D) and successfully retrieves the gold-standard reference document (PMID36045041), while baseline RAG systems fail on both metrics. Further qualitative examples of responses from the various LLMs and RAG models are provided in **Supplementary Table 2** and **Supplementary Table 3**.

The evaluation process involves submitting each question to the system, retrieving the Top-10 ranked documents from the 5,059-document corpus, generating answers based on retrieved content, and assessing both answer correctness and whether the designated source document appears in Top-K positions. To ensure robust and reliable performance assessment, each model was evaluated 5 times with identical settings, and we calculated both the mean and standard deviation across these repeated runs to account for potential variability in model outputs. This dual approach captures both information retrieval effectiveness and answer synthesis performance while providing characterizing run-to-run variability.

**Data and code availability are described in the corresponding sections of the manuscript.**

## Baseline

To comprehensively contextualize and evaluate the performance of PharmkGPT, we rigorously compared its capabilities against several established baseline approaches. These baselines represent different paradigms of question-answering systems, ranging from direct LLM generation to various forms of retrieval-augmented generation:

LLM-only: This category serves as a direct generation baseline where responses are produced by LLMs without external retrieval mechanisms. For this purpose, we employed a suite of models, including Qwen3-32B[74], DeepSeek-R1-32B[75], Gemma3-27B[60], LLaMA3-8B[76], and LLaMA2-13B[77], to represent a variety of modern architectures and scales. Detailed information on these LLMs is provided in the Table **2**. All models were deployed using the Ollama inference framework on local GPU clusters equipped with eight NVIDIA RTX 4090 GPUs (24GB each), operating with float16 precision for efficient memory usage. To ensure fair comparison, all models were evaluated using identical evaluation datasets and standardized prompts. The Gemma3-27B model served as the backbone LLM for the PharmkGPT system. For the matched RAG comparisons described in the Supplementary Information, SemanticRAG, HippoRAG2, LightRAG and PharmkGPT used Gemma3-27B with the same answer prompt and decoding settings.

Semantic RAG: This baseline represents a standard RAG framework[15] without the KG augmentation that defines PharmkGPT. It employs a semantic-based retrieval approach, transforming text chunks from source documents into vector embeddings. Upon receiving a query, it retrieves the most semantically similar chunks, concatenates them into the prompt, and feeds this augmented input to the LLM for response generation. This method serves to establish the performance of a conventional RAG system, allowing for a direct comparison with PharmkGPT's graph-enhanced capabilities.

HippoRAG 2[23]: A neurobiologically-inspired retrieval-augmented framework designed to address the associativity gap in traditional RAG models. The core of this method is to first construct a KG from text and then utilize the Personalized PageRank algorithm to perform multi-hop retrieval on the graph, thereby more effectively connecting and leveraging disparate information.

LightRAG[24]: A lightweight variant of GraphRAG. LightRAG extracts entities and relations from source texts and associates each entity with a brief description. At inference, entity-level information is retrieved based on the query, concatenated with the query itself, and used as input for LLM-based answer generation.

## Additional Validation and Sensitivity Analyses

To evaluate generalizability beyond the internal benchmark, PharmkGPT-derived evidence was assessed on the 1,000-question expert-labelled PQA-L subset of PubMedQA under gold-context, closed-book, PharmkGPT-retrieved-context, and non-KG semantic retrieval with reranking conditions. For this experiment, a dedicated index was constructed independently of the AD–delirium corpus using only the dataset-provided CONTEXTS; questions, final decision, and LONG_ANSWER were excluded from indexing. The KG index provided retrievable content for 972/1,000 reference

PMIDs, while all 1,000 questions remained in the evaluation denominator (Supplementary Methods). Retrieval robustness was also assessed by comparing the 5,059-abstract corpus with the full 284,698-abstract corpus using the same 1,045 questions and reference PMIDs. A 100-question free-form evidence-grounded QA experiment compared the Full-KG and component-disabled configurations under blinded evaluation by two reviewers.

One-component ablations disabled KG expansion, graph filtering, reranking, entity weighting, MST filtering, n-gram overlap edges, or PubTator-linked entities, while Semantic-only and Semantic-only + Reranker controls were included. Additional comparisons evaluated GPT-5.2 and Gemini 3.1 Pro Preview in closed-book settings, Microsoft GraphRAG 3.1.1, and a generic iText2KG + KG2RAG pipeline without PharmkGPT-specific biomedical prompts or PubTator integration.

Computational characteristics were examined in a five-abstract incremental KG-construction demonstration and representative Neo4j graph queries. Potentially conflicting relations were retained with source provenance and were not automatically reconciled. A 30-item external gene-phenotype association benchmark was constructed from frozen ClinVar, PanelApp, and HPO source snapshots. Complete protocols and scope limitations for these analyses are provided in the Supplementary Methods.

## Statistical Analysis

All analyses were performed in Python 3.10.16 using the scipy package (version 1.16.1). Each model was evaluated on the 1,045 questions across five runs, with accuracy reported as mean ± standard deviation across runs. For statistical inference, correctness was averaged across the five runs within each question, and two-sided paired t-tests were performed on the question-level means, treating questions rather than individual runs as the units of analysis. Holm–Bonferroni correction was applied across the eight comparisons between PharmkGPT and the baseline models, separately for the overall benchmark and each biomedical domain. Statistical significance was assessed at $\alpha = 0.05$ using Holm-adjusted P values.

Effect sizes were reported as absolute accuracy differences and relative error reductions. Marginal 95% confidence intervals were estimated using 20,000 question-clustered bootstrap resamples, preserving repeated observations and paired model results within each question. Additional paired binary outcomes were evaluated using exact two-sided McNemar tests, with adjustments for multiple comparisons where appropriate. Paired bootstrap or sign-flip procedures were used for continuous paired outcomes, and inter-reviewer reliability was evaluated using exact agreement and Cohen's kappa. Experiment-specific statistical procedures and comparison families are detailed in the Supplementary Information.

## Data availability

The benchmark dataset and retrieval corpus used for PharmkGPT evaluation are openly available for research purposes. The benchmark datasets, curated retrieval corpus, and record-level evaluation outputs supporting this study are publicly available at https://github.com/Furi5/PharmkGPT. These include 1,045 expert-curated questions, reference answers, five-run predictions, retrieval rankings, ablation results, external validation outputs, and human evaluation records. The repository provides machine-readable data, file documentation, and scripts for reproducing the reported evaluation metrics from saved outputs. The full-corpus KG and application runtime data are separately archived on Figshare at https://doi.org/10.6084/m9.figshare.33465691. The dataset comprises 1,045 expert-curated questions (546 binary and 499 four-option items) mapped to 1,041 distinct source PubMed abstracts (Supplementary Data 1). The curated retrieval corpus contains 5,059 unique PubMed abstracts, comprising 1,041 source abstracts and 4,018 unique non-source abstracts, together with the corresponding question–source mappings (Supplementary Data 2).

## Code availability

**The source code supporting this study, including the KG-construction, retrieval and web-interface components, is publicly available at https://github.com/Furi5/PharmkGPT.**

# Figure legends

**Fig. 1 | Overview of the PharmkGPT framework and study design. a**, Construction of the Alzheimer’s disease (AD)–delirium knowledge graph (KG) from PubMed title-and-abstract records. Biomedical entities and source-linked relationships are extracted, normalized and represented together with document embeddings for downstream retrieval. **b**, KG-enhanced retrieval-augmented generation workflow. Semantic retrieval identifies candidate documents and entities, followed by graph-guided expansion, filtering and reranking to construct the literature context supplied to the answer-generation model. **c**, Example downstream application in which experimentally derived candidate genes or proteins are queried against PharmkGPT to organize literature evidence and support hypothesis generation.

**Fig. 2 | Literature composition and knowledge-graph characteristics for Alzheimer’s disease and delirium. a**, Annual numbers of PubMed abstracts included in the AD and delirium corpora from 2000 to 2025. The red line indicates the combined annual count across the two disease-specific corpora. **b**, Distribution of the major biomedical entity types represented in the constructed KGs. **c**, Frequencies of the 20 most common relation labels among extracted relations. **d**, Distribution of relations according to the biomedical entity types connected by the extracted triplets. **e**, Example source-linked AD–delirium subgraph integrating molecular entities and relationships reported across selected publications.

**Fig. 3 | Response accuracy across biomedical benchmark domains.** Accuracy of PharmkGPT and the evaluated baseline systems for **a**, the overall 1,045-question benchmark and the **b**, Clinical, **c**, Genetic, **d**, Cell, **e**, Pathway and **f**, Metabolism domains. Values represent mean accuracy across five runs; error bars indicate s.d. Statistical comparisons between PharmkGPT and individual baselines were performed using two-sided paired t-tests on per-question mean correctness across five runs, with Holm correction applied separately within each domain. Statistical significance was assessed at Holm-adjusted $P < 0.05$ ($*P < 0.05$; $**P < 0.01$; ns, not significant). Exact adjusted P values and effect sizes are reported in Supplementary Table 1.

**Fig. 4 | Exact-source retrieval performance across biomedical benchmark domains.** Exact-source Recall@K as a function of retrieval depth ($K = 1–10$) for

PharmkGPT, SemanticRAG, LightRAG and HippoRAG2 across **a**, the overall benchmark and the **b**, Clinical, **c**, Genetic, **d**, Cell, **e**, Pathway and **f**, Metabolism domains. A retrieval hit requires recovery of the designated source PMID from which the benchmark question was constructed; alternative publications supporting the same answer are not counted as exact-source hits. For Full PharmkGPT, exact-source Recall@1, Recall@5 and Recall@10 were 90.14%, 96.56% and 97.13%, respectively.

**Fig. 5 | Entity composition of knowledge graphs constructed by PharmkGPT, HippoRAG2 and LightRAG.** Horizontal bars show the total numbers of entities generated by each system and the mapped proportions assigned to selected biomedical entity categories, including genes, diseases, chemicals, proteins and pathways. PharmkGPT, HippoRAG2 and LightRAG produced 19,330, 62,524 and 31,663 entities, respectively. Because the systems use different native entity-extraction, normalization and graph-construction procedures, the distributions characterize the resulting graph composition and are not a controlled measure of retrieval quality.

**Fig. 6 | Literature evidence associated with proteomics-derived candidate genes in delirium and Alzheimer’s disease.** Candidate genes from a prior proteomics analysis were queried using PharmkGPT. The matrix summarizes whether literature retrieved by the system contained disease co-mentions and evidence classified as direct or indirect for delirium and AD. Colours indicate the evidence category assigned by the literature-synthesis workflow; absence of a marked association indicates that the corresponding evidence category was not identified in the retrieved literature.

**Fig. 7 | Web-based PharmkGPT interface for literature-grounded biomedical exploration.** The interface accepts natural-language questions related to Alzheimer’s disease, delirium and associated biomedical entities. Retrieved evidence is presented together with an LLM-generated response, a question-related KG subgraph showing relationships among retrieved entities, and source-linked PubMed abstracts that allow users to inspect the literature supporting the generated response.

**Fig. 8 | Example of benchmark answer and exact-source retrieval evaluation.** Representative benchmark question concerning IL6ST methylation in delirium. PharmkGPT generates the expert-validated answer (option D) and retrieves the designated source article, PMID36045041, within the Top 10. The example illustrates the

two evaluation dimensions used in the internal benchmark: answer correctness and recovery of the designated source PMID within the ranked retrieval results.

**Table. 1| Selected biomedical relation-type counts across knowledge-graph construction pipelines.**

| Relation Type | PharmkGPT (Count) | HippoRAG2 (Count) | LightRAG (Count) |
| --- | --- | --- | --- |
| **Gene–Disease** | 13,660 | 1,092 | – |
| **Gene–Gene** | 6,530 | 898 | – |
| **Disease–Disease** | 13,051 | 455 | – |
| **Chemical–Gene** | 8,619 | 21 | – |
| **Chemical–Disease** | 13,182 | 19 | – |
| **Gene–Pathway** | 668 | 456 | – |
| **Pathway–Disease** | 311 | 189 | – |
| **Pathway–Pathway** | 24 | 46 | – |
| **Protein–Disease** | 728 | – | – |
| **Metabolite–Gene** | 117 | – | – |
| **Total** | 103,315 | 97,472 | 38,041 |

**Table 2| Comparison of the different LLMs used in the study.**

| Model | Training Corpus | Model Size | Data Size | Other Key Features | Framework | Use Case |
|---|---|---|---|---|---|---|
| LLAMA2-13B | Varied (details not publicly disclosed) | 13 billion parameters | Not publicly disclosed | Focused on specific tasks and domains | Ollama | Baseline |
| LLAMA3-8B | All tokens are collected from publicly available sources. Training dataset includes four times more code than what was used in Llama 2. | 8 billion parameters | 15 Trillion Tokens of pre-training data | Multilingual Capability (training data includes over 5% non-English content, covering more than 30 languages) | Ollama | Baseline |
| Qwen3-32B | All tokens are collected from a mix of publicly available sources, including web text and PDF documents. The dataset was augmented with synthetic math and code data, generated by the specialized Qwen2.5-Math and Qwen2.5-Coder models, to increase the volume of data in these domains. | 32 billion parameters | 36 Trillion tokens of pre-training data | Multilingual Capability (training data covering 119 languages and dialects) | Ollama | Baseline |
| Gemma3-27B | All tokens are from publicly available sources. The dataset includes more code, multilingual text, and image-text pairs than | 27 billion parameters | 14 Trillion tokens of pre-training data | Multimodal capability (supports image inputs via SigLIP encoder; Pan & Scan enables flexible resolutions). Multilingual capability | Ollama | PharmkGPT base |
| | Gemma 2, with safety and quality filtering applied. | | | (increased multilingual data coverage; includes monolingual and parallel corpora). | | |
| DeepSeek-R1-32B | No additional pretraining was performed. Fine-tuning and reinforcement learning used publicly available and model-generated data, including curated reasoning trajectories and cold-start CoT samples. | 32 billion parameters | 800K examples (600K reasoning + 200K general-purpose) for supervised fine-tuning, plus large-scale reinforcement learning. | DeepSeek-R1 develops strong reasoning abilities purely through large-scale reinforcement learning. It naturally learns to reflect and generate structured chain-of-thought without supervised pretraining. | Ollama | Baseline |

# Acknowledgements

The authors acknowledge the computational and technical support provided by MindRank AI and MindRank Technologies Ltd. for the development and deployment of the PharmkGPT platform. This project was supported by Wellcome Leap’s Dynamic Resilience Program (jointly funded by Temasek Trust) to E.F.F. (with co-PIs L.O.W., G.S., D.C.R., G.Y., and Z.M.N. E.F.F. was supported by Cure Alzheimer’s Fund (#282952; #284930), HELSE SØR-ØST (#2020001, #2021021, #2023093), the Research Council of Norway (#262175, #334361), Molecule AG/VITADAO (#282942), NordForsk Foundation (#119986), the National Natural Science Foundation of China (#81971327), Akershus University Hospital (#269901, #261973, #262960), the Civitan Norges Forskningsfond for Alzheimers sykdom (#281931), the Czech Republic-Norway KAPPA programme (with Martin Vyhnálek, #TO01000215), the Rosa sløyfe/Norwegian Cancer Society & Norwegian Breast Cancer Society (#207819), HORIZON-TMA-MSCA-DN (#101073251, with Riekelt Houtkooper), (#104617), and the Alzheimer’s Association (PTC-Gene-25-1439553). Guang Yang was supported in part by the ERC IMI (101005122), the H2020 (952172), the MRC (MC/PC/21013), the Royal Society (IEC\NSFC\211235), the NVIDIA Academic Hardware Grant Program, the SABER project supported by Boehringer Ingelheim Ltd, NIHR Imperial Biomedical Research Centre (RDA01), The Wellcome Leap Dynamic resilience program (co-funded by Temasek Trust), UKRI guarantee funding for Horizon Europe MSCA Postdoctoral Fellowships (EP/Z002206/1), UKRI MRC Research Grant, TFS Research Grants (MR/U506710/1), Swiss National Science Foundation (Grant No. 220785), and the UKRI Future Leaders Fellowship (MR/V023799/1, UKRI2738).

# Ethics declarations

This study involved no new recruitment of human participants, collection of human specimens, or animal experiments. The computational analyses were based on publicly available literature and biomedical knowledge resources, together with a predefined candidate-gene list derived from a prior proteomics analysis. No additional ethics approval was required for the computational analyses reported in this study.

## Competing interests

Zhangming Niu, Li Fu, Xianglu Xiao, Wenfan Wu, Shenglong Deng, Xiaofeng Wang, Lingkang Kong and Jieen Deng are affiliated with MindRank AI and/or MindRank Technologies Ltd. MindRank supports the development and deployment of the PharmkGPT platform described in this study. Evandro Fei Fang is a co-owner of Fang-S Consultation AS (organization number 931 410 717) and NO-Age AS (organization number 933 219 127). He has a material transfer agreement (MTA) with LMITO Therapeutics Inc. (South Korea), a Cooperative Research and Development Agreement (CRADA) with ChromaDex (USA), a commercialization agreement with Molecule AG/VitaDAO, and MTAs with GeneHarbor Biotechnologies Limited (Hong Kong, China) and Hong Kong Longevity Science Laboratory (Hong Kong, China). He serves as a consultant to MindRank AI (China), NYO3 (Norway), AgeLab (Vitality Nordic AS, Norway), and Hong Kong Longevity Science Laboratory (Hong Kong, China). Geir Selbæk has received honoraria for lectures from Eisai and Eli Lilly and has participated in advisory boards for Eisai, Roche and Eli Lilly concerning disease-modifying treatments for Alzheimer’s disease. David C. Rubinsztein serves as a consultant to Aladdin Healthcare Technologies Ltd., MindRank AI, Nido Biosciences, Retro Biosciences, Drishti Discoveries, Carlyle Investment Management LLC, Alexion Pharma International Operations Limited and PAQ Therapeutics. **The remaining authors declare no competing interests.**

Additional Information

**Publisher’s note:** Springer Nature remains neutral with regard to jurisdictional claims in published maps and institutional affiliations.

## Contributions

Zhangming Niu, Li Fu, Xianglu Xiao, and Guang Yang proposed the concept and designed the methodology. Li Fu, Xianglu Xiao, Shenglong Deng, and Wenfan Wu collected the dataset. Li Fu, Xianglu Xiao, and Alice Ai constructed the benchmark dataset. Li Fu and Xianglu Xiao implemented the model and performed the experiments. Li Fu, Xianglu Xiao, Shenglong Deng, Alice Ai, Xiaofeng Wang, Xinyue Zhang, Jieen

Deng, and Evandro Fei Fang analyzed the experimental results. Li Fu, Xianglu Xiao, and Lingkang Kong developed the website. Zhangming Niu and Guang Yang contributed to supervision, project administration, and funding acquisition. Li Fu and Xianglu Xiao drafted the initial manuscript. Zhangming Niu, Wenfan Wu, Shenglong Deng, Nan Yang, and Yingying Fang provided model improvement advisory. Alice Ai, Leiv Otto Watne, David C. Rubinsztein, and Evandro Fei Fang provided guidance on delirium knowledge, biological insights, and application-wise discussion. All authors contributed to manuscript writing (Review & Editing).

# Fig. 1

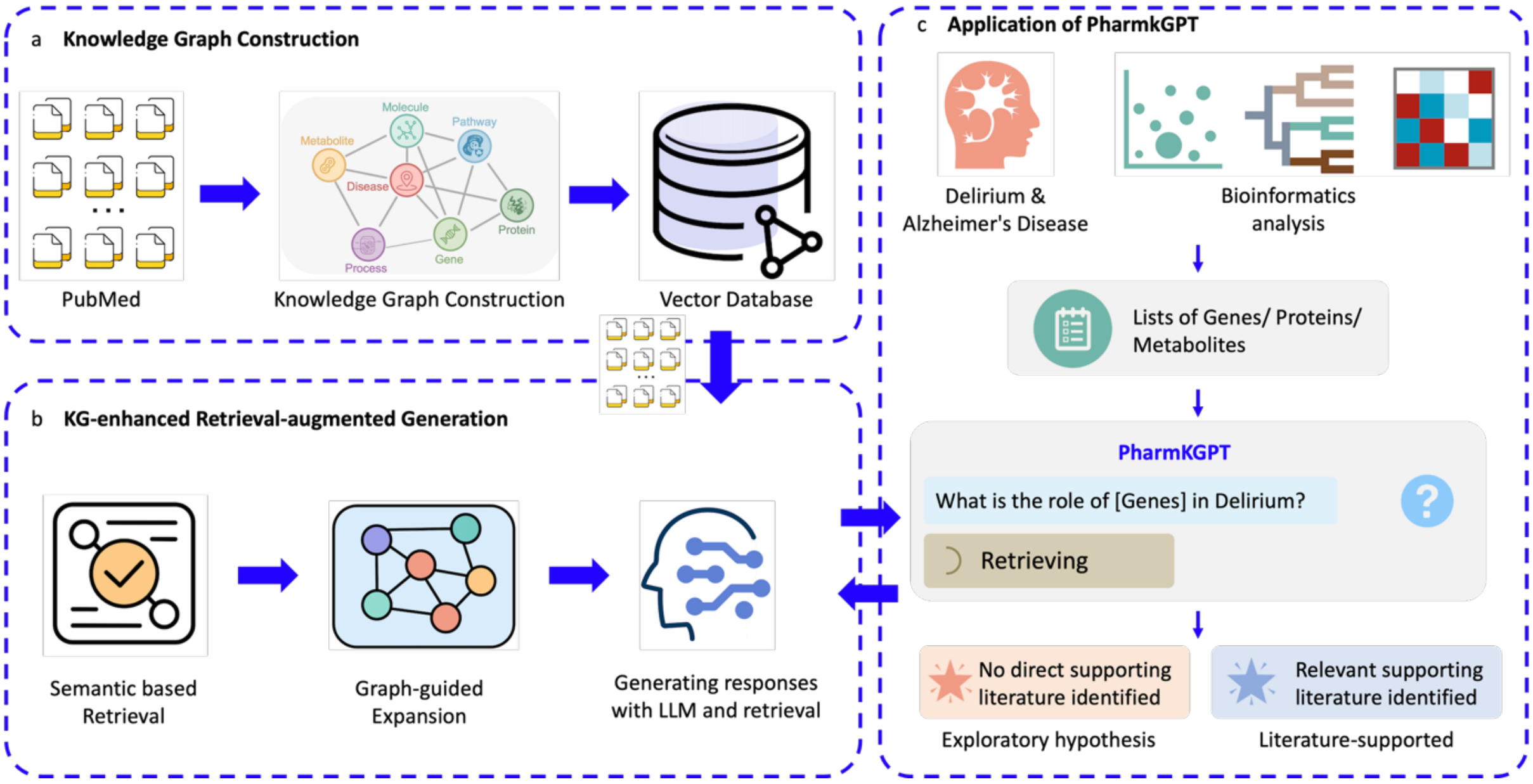

a Knowledge Graph Construction
PubMed
Molecule
Pathway
Metabolite
Disease
Protein
Gene
Process
Knowledge Graph Construction
Vector Database
b KG-enhanced Retrieval-augmented Generation
Semantic based Retrieval
Graph-guided Expansion
Generating responses with LLM and retrieval
c Application of PharmkGPT
Delirium & Alzheimer's Disease
Bioinformatics analysis
Lists of Genes/ Proteins/ Metabolites
PharmKGPT
What is the role of [Genes] in Delirium?
?
Retrieving
No direct supporting literature identified
Exploratory hypothesis
Relevant supporting literature identified
Literature-supported

# Fig. 2

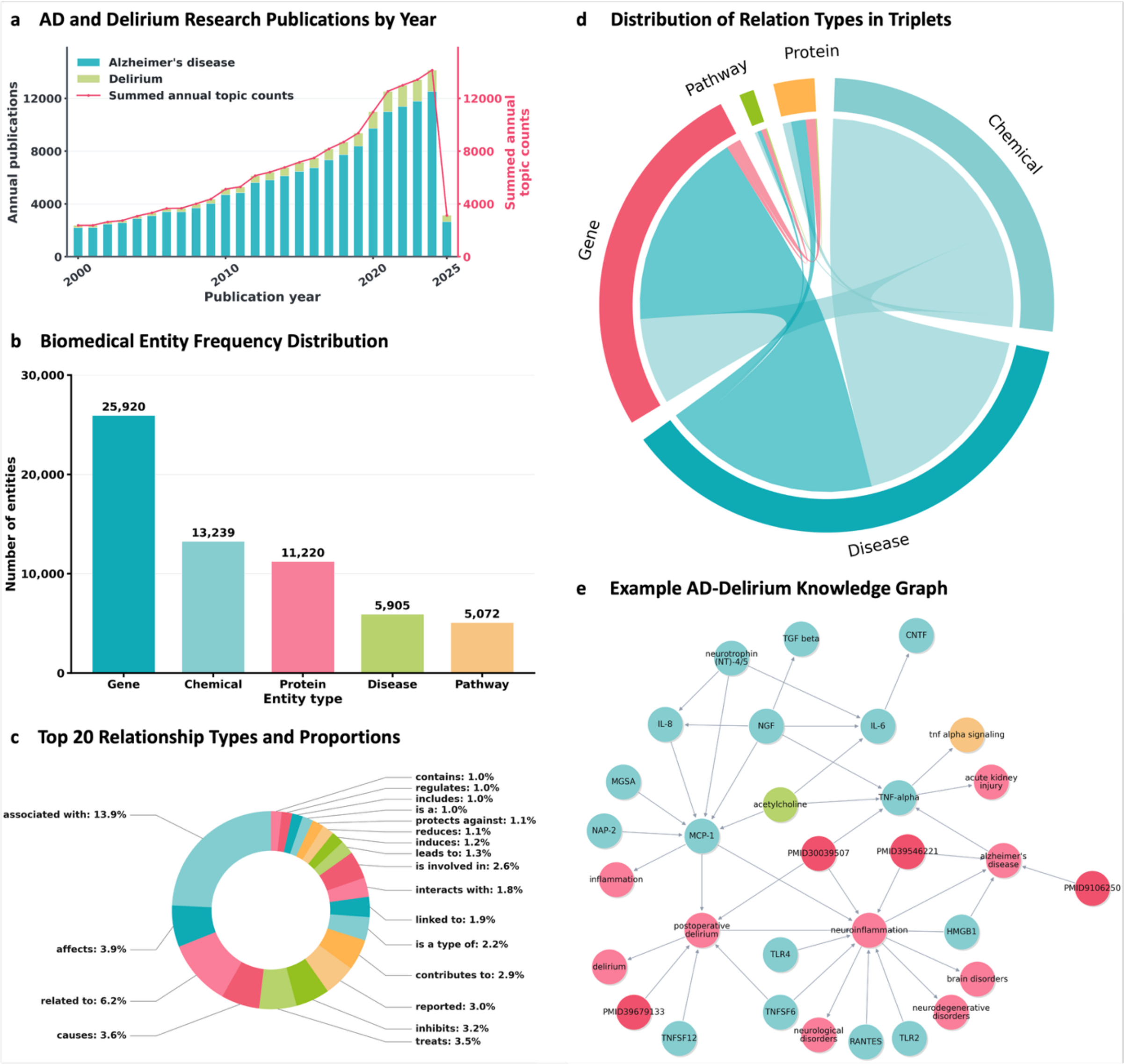

a AD and Delirium Research Publications by Year
Alzheimer's disease
Delirium
Summed annual topic counts
Annual publications
0
4000
8000
12000
Summed annual topic counts
0
4000
8000
12000
2000
2010
2020
2025
Publication year
b Biomedical Entity Frequency Distribution
Number of entities
0
10,000
20,000
30,000
25,920
13,239
11,220
5,905
5,072
Gene
Chemical
Protein
Disease
Pathway
Entity type
c Top 20 Relationship Types and Proportions
contains: 1.0%
regulates: 1.0%
includes: 1.0%
is a: 1.0%
protects against: 1.1%
reduces: 1.1%
induces: 1.2%
leads to: 1.3%
is involved in: 2.6%
interacts with: 1.8%
linked to: 1.9%
is a type of: 2.2%
contributes to: 2.9%
reported: 3.0%
inhibits: 3.2%
treats: 3.5%
causes: 3.6%
related to: 6.2%
affects: 3.9%
associated with: 13.9%
d Distribution of Relation Types in Triplets
Gene
Pathway
Protein
Chemical
Disease
e Example AD-Delirium Knowledge Graph
neurotrophin (NT)-4/5
TGF beta
CNTF
IL-8
NGF
IL-6
tnf alpha signaling
MGSA
acetylcholine
TNF-alpha
acute kidney injury
NAP-2
MCP-1
PMID30039507
PMID39546221
alzheimer's disease
inflammation
PMID9106250
postoperative delirium
neuroinflammation
HMGB1
TLR4
delirium
brain disorders
PMID39679133
TNFSF6
neurodegenerative disorders
TNFSF12
neurological disorders
RANTES
TLR2

**Fig 3.**

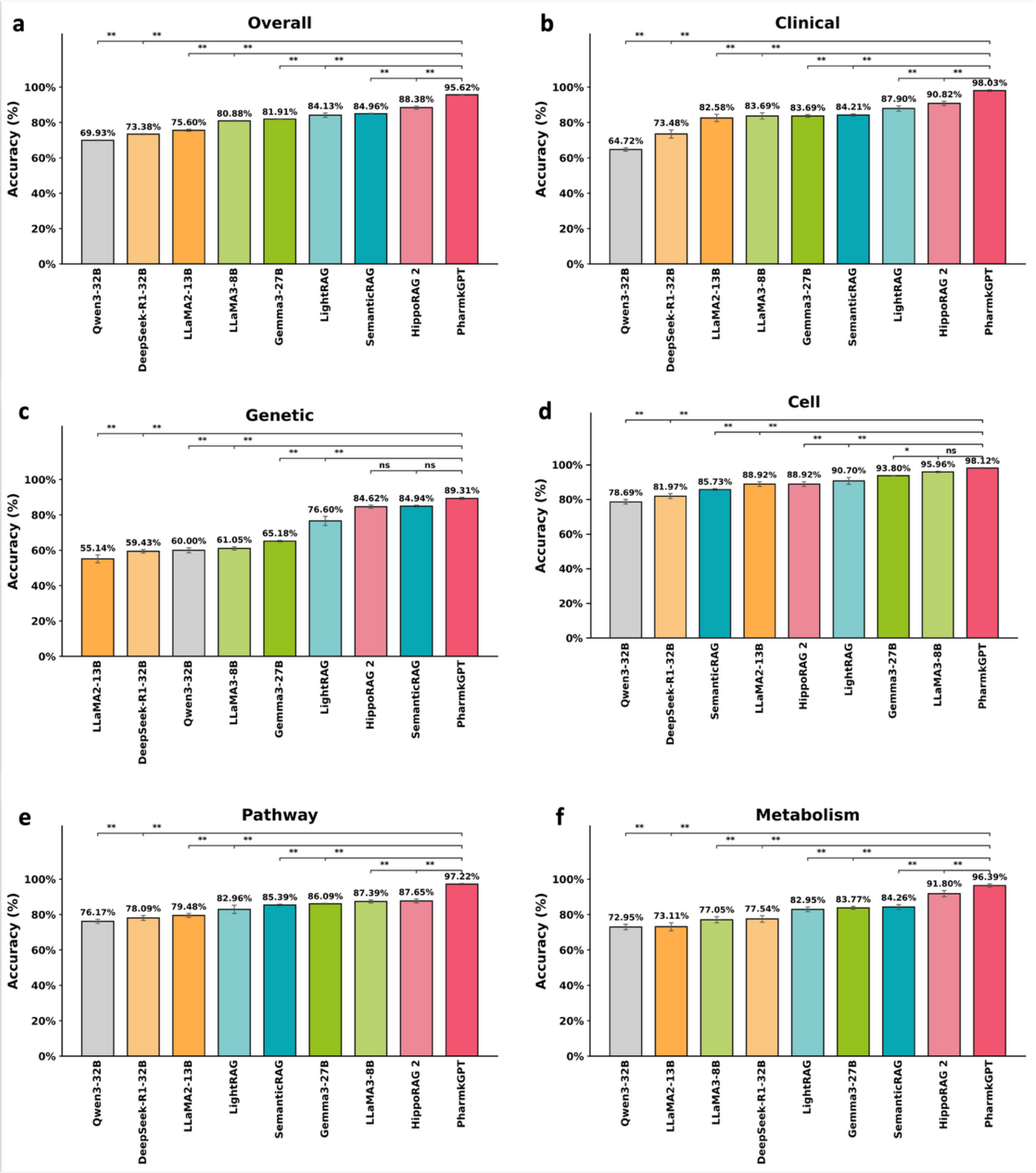

a
Overall
Accuracy (%)
0% 20% 40% 60% 80% 100%
** ** ** ** ** ** ** **
Qwen3-32B 69.93%
DeepSeek-R1-32B 73.38%
LLaMA2-13B 75.60%
LLaMA3-8B 80.88%
Gemma3-27B 81.91%
LightRAG 84.13%
SemanticRAG 84.96%
HippoRAG 2 88.38%
PharmkGPT 95.62%
b
Clinical
Accuracy (%)
0% 20% 40% 60% 80% 100%
** ** ** ** ** ** ** **
Qwen3-32B 64.72%
DeepSeek-R1-32B 73.48%
LLaMA2-13B 82.58%
LLaMA3-8B 83.69%
Gemma3-27B 83.69%
SemanticRAG 84.21%
LightRAG 87.90%
HippoRAG 2 90.82%
PharmkGPT 98.03%
c
Genetic
Accuracy (%)
0% 20% 40% 60% 80% 100%
** ** ** ** ** ** ns ns
LLaMA2-13B 55.14%
DeepSeek-R1-32B 59.43%
Qwen3-32B 60.00%
LLaMA3-8B 61.05%
Gemma3-27B 65.18%
LightRAG 76.60%
HippoRAG 2 84.62%
SemanticRAG 84.94%
PharmkGPT 89.31%
d
Cell
Accuracy (%)
0% 20% 40% 60% 80% 100%
** ** ** ** ** ** * ns
Qwen3-32B 78.69%
DeepSeek-R1-32B 81.97%
SemanticRAG 85.73%
LLaMA2-13B 88.92%
HippoRAG 2 88.92%
LightRAG 90.70%
Gemma3-27B 93.80%
LLaMA3-8B 95.96%
PharmkGPT 98.12%
e
Pathway
Accuracy (%)
0% 20% 40% 60% 80% 100%
** ** ** ** ** ** ** **
Qwen3-32B 76.17%
DeepSeek-R1-32B 78.09%
LLaMA2-13B 79.48%
LightRAG 82.96%
SemanticRAG 85.39%
Gemma3-27B 86.09%
LLaMA3-8B 87.39%
HippoRAG 2 87.65%
PharmkGPT 97.22%
f
Metabolism
Accuracy (%)
0% 20% 40% 60% 80% 100%
** ** ** ** ** ** ** **
Qwen3-32B 72.95%
LLaMA2-13B 73.11%
LLaMA3-8B 77.05%
DeepSeek-R1-32B 77.54%
LightRAG 82.95%
Gemma3-27B 83.77%
SemanticRAG 84.26%
HippoRAG 2 91.80%
PharmkGPT 96.39%

**Fig 4.**

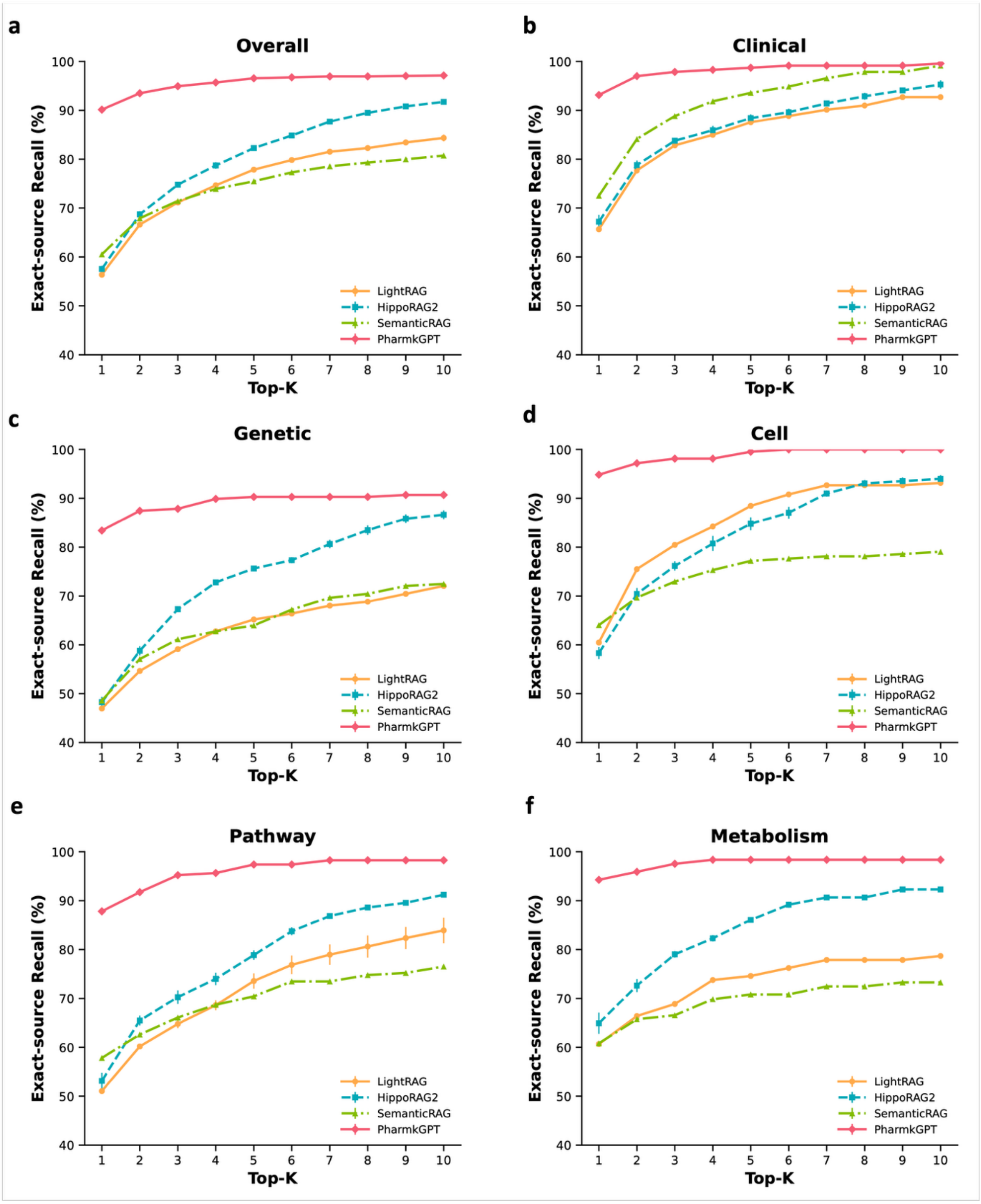

a
Overall
Exact-source Recall (%)
100
90
80
70
60
50
40
1 2 3 4 5 6 7 8 9 10
Top-K
LightRAG
HippoRAG2
SemanticRAG
PharmkGPT
b
Clinical
Exact-source Recall (%)
100
90
80
70
60
50
40
1 2 3 4 5 6 7 8 9 10
Top-K
LightRAG
HippoRAG2
SemanticRAG
PharmkGPT
c
Genetic
Exact-source Recall (%)
100
90
80
70
60
50
40
1 2 3 4 5 6 7 8 9 10
Top-K
LightRAG
HippoRAG2
SemanticRAG
PharmkGPT
d
Cell
Exact-source Recall (%)
100
90
80
70
60
50
40
1 2 3 4 5 6 7 8 9 10
Top-K
LightRAG
HippoRAG2
SemanticRAG
PharmkGPT
e
Pathway
Exact-source Recall (%)
100
90
80
70
60
50
40
1 2 3 4 5 6 7 8 9 10
Top-K
LightRAG
HippoRAG2
SemanticRAG
PharmkGPT
f
Metabolism
Exact-source Recall (%)
100
90
80
70
60
50
40
1 2 3 4 5 6 7 8 9 10
Top-K
LightRAG
HippoRAG2
SemanticRAG
PharmkGPT

**Fig 5.**

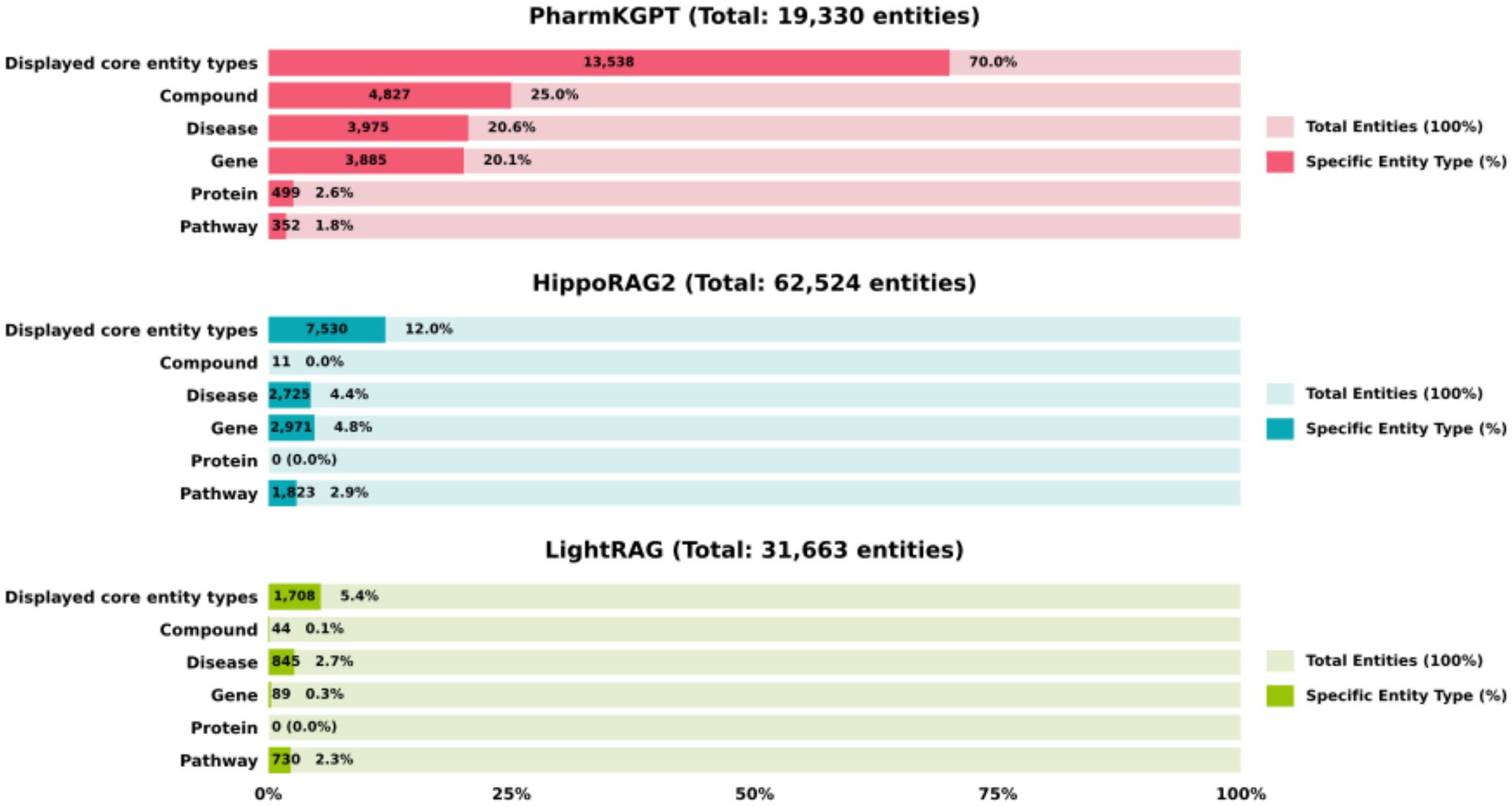

PharmKGPT (Total: 19,330 entities)
Displayed core entity types 13,538 70.0%
Compound 4,827 25.0%
Disease 3,975 20.6%
Gene 3,885 20.1%
Protein 499 2.6%
Pathway 352 1.8%
Total Entities (100%)
Specific Entity Type (%)
HippoRAG2 (Total: 62,524 entities)
Displayed core entity types 7,530 12.0%
Compound 11 0.0%
Disease 2,725 4.4%
Gene 2,971 4.8%
Protein 0 (0.0%)
Pathway 1,823 2.9%
Total Entities (100%)
Specific Entity Type (%)
LightRAG (Total: 31,663 entities)
Displayed core entity types 1,708 5.4%
Compound 44 0.1%
Disease 845 2.7%
Gene 89 0.3%
Protein 0 (0.0%)
Pathway 730 2.3%
Total Entities (100%)
Specific Entity Type (%)
0% 25% 50% 75% 100%

**Fig 6.**

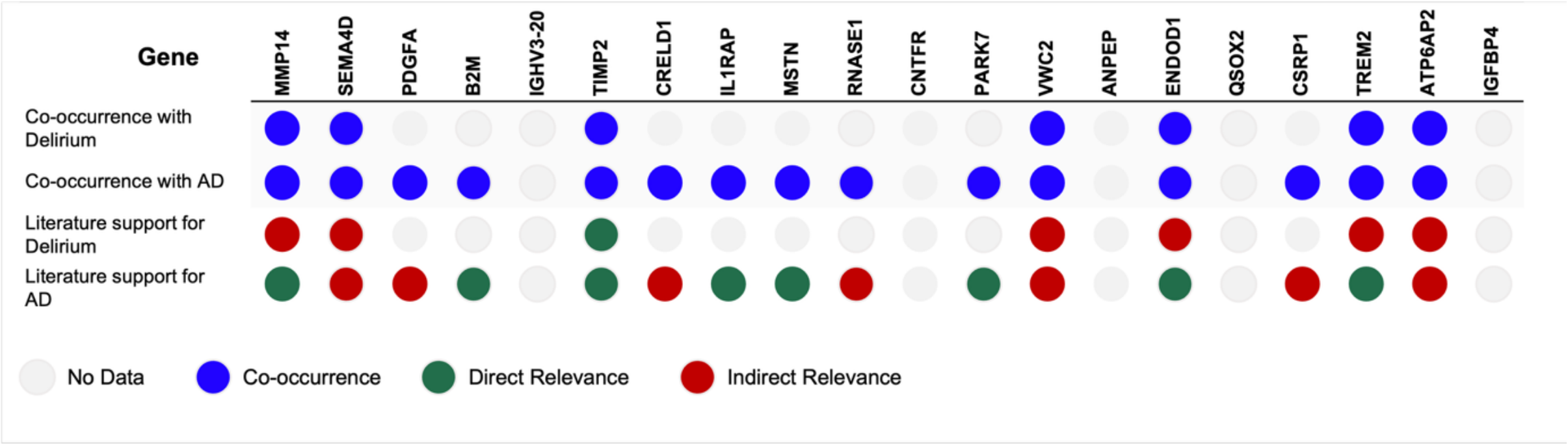

Gene
MMP14
SEMA4D
PDGFA
B2M
IGHV3-20
TIMP2
CRELD1
IL1RAP
MSTN
RNASE1
CNTFR
PARK7
VWC2
ANPEP
ENDOD1
QSOX2
CSRP1
TREM2
ATP6AP2
IGFBP4
Co-occurrence with Delirium
Co-occurrence with AD
Literature support for Delirium
Literature support for AD
No Data
Co-occurrence
Direct Relevance
Indirect Relevance

**Fig 7.**

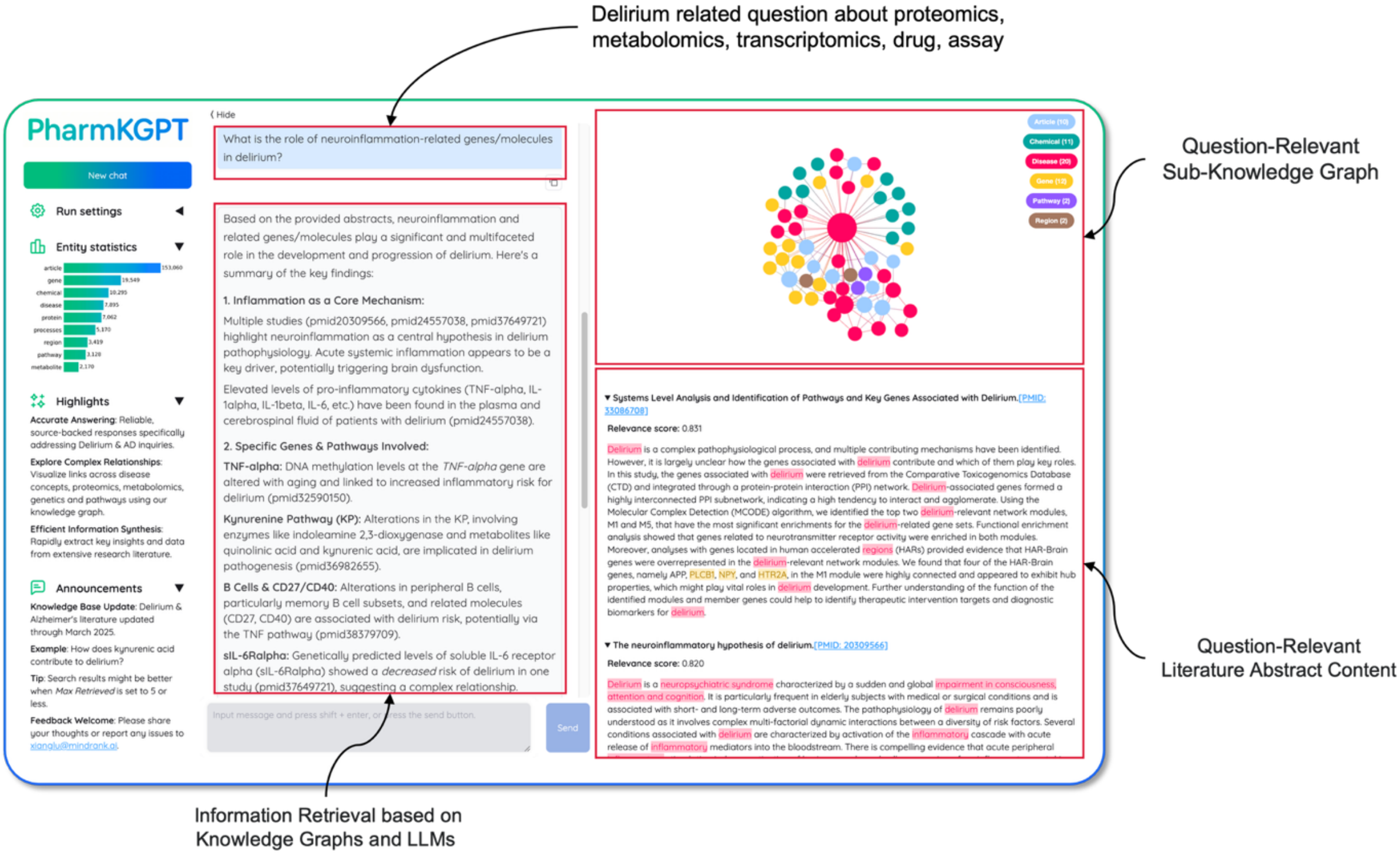

Delirium related question about proteomics, metabolomics, transcriptomics, drug, assay
PharmKGPT
New chat
Run settings
Entity statistics
article 153,060
gene 19,549
chemical 10,295
disease 7,895
protein 7,062
processes 5,170
region 3,419
pathway 3,128
metabolite 2,170
Highlights
Accurate Answering: Reliable, source-backed responses specifically addressing Delirium & AD inquiries.
Explore Complex Relationships: Visualize links across disease concepts, proteomics, metabolomics, genetics and pathways using our knowledge graph.
Efficient Information Synthesis: Rapidly extract key insights and data from extensive research literature.
Announcements
Knowledge Base Update: Delirium & Alzheimer's literature updated through March 2025.
Example: How does kynurenic acid contribute to delirium?
Tip: Search results might be better when Max Retrieved is set to 5 or less.
Feedback Welcome: Please share your thoughts or report any issues to xianglu@mindrank.ai.
Hide
What is the role of neuroinflammation-related genes/molecules in delirium?
Based on the provided abstracts, neuroinflammation and related genes/molecules play a significant and multifaceted role in the development and progression of delirium. Here's a summary of the key findings:
1. Inflammation as a Core Mechanism:
Multiple studies (pmid20309566, pmid24557038, pmid37649721) highlight neuroinflammation as a central hypothesis in delirium pathophysiology. Acute systemic inflammation appears to be a key driver, potentially triggering brain dysfunction.
Elevated levels of pro-inflammatory cytokines (TNF-alpha, IL-1alpha, IL-1beta, IL-6, etc.) have been found in the plasma and cerebrospinal fluid of patients with delirium (pmid24557038).
2. Specific Genes & Pathways Involved:
TNF-alpha: DNA methylation levels at the TNF-alpha gene are altered with aging and linked to increased inflammatory risk for delirium (pmid32590150).
Kynurenine Pathway (KP): Alterations in the KP, involving enzymes like indoleamine 2,3-dioxygenase and metabolites like quinolinic acid and kynurenic acid, are implicated in delirium pathogenesis (pmid36982655).
B Cells & CD27/CD40: Alterations in peripheral B cells, particularly memory B cell subsets, and related molecules (CD27, CD40) are associated with delirium risk, potentially via the TNF pathway (pmid38379709).
sIL-6Ralpha: Genetically predicted levels of soluble IL-6 receptor alpha (sIL-6Ralpha) showed a decreased risk of delirium in one study (pmid37649721), suggesting a complex relationship.
Input message and press shift + enter, or press the send button.
Send
Article (10)
Chemical (11)
Disease (20)
Gene (12)
Pathway (2)
Region (2)
Systems Level Analysis and Identification of Pathways and Key Genes Associated with Delirium.[PMID: 33086708]
Relevance score: 0.831
Delirium is a complex pathophysiological process, and multiple contributing mechanisms have been identified. However, it is largely unclear how the genes associated with delirium contribute and which of them play key roles. In this study, the genes associated with delirium were retrieved from the Comparative Toxicogenomics Database (CTD) and integrated through a protein-protein interaction (PPI) network. Delirium-associated genes formed a highly interconnected PPI subnetwork, indicating a high tendency to interact and agglomerate. Using the Molecular Complex Detection (MCODE) algorithm, we identified the top two delirium-relevant network modules, M1 and M5, that have the most significant enrichments for the delirium-related gene sets. Functional enrichment analysis showed that genes related to neurotransmitter receptor activity were enriched in both modules. Moreover, analyses with genes located in human accelerated regions (HARs) provided evidence that HAR-Brain genes were overrepresented in the delirium-relevant network modules. We found that four of the HAR-Brain genes, namely APP, PLCB1, NPY, and HTR2A, in the M1 module were highly connected and appeared to exhibit hub properties, which might play vital roles in delirium development. Further understanding of the function of the identified modules and member genes could help to identify therapeutic intervention targets and diagnostic biomarkers for delirium.
The neuroinflammatory hypothesis of delirium.[PMID: 20309566]
Relevance score: 0.820
Delirium is a neuropsychiatric syndrome characterized by a sudden and global impairment in consciousness, attention and cognition. It is particularly frequent in elderly subjects with medical or surgical conditions and is associated with short- and long-term adverse outcomes. The pathophysiology of delirium remains poorly understood as it involves complex multi-factorial dynamic interactions between a diversity of risk factors. Several conditions associated with delirium are characterized by activation of the inflammatory cascade with acute release of inflammatory mediators into the bloodstream. There is compelling evidence that acute peripheral
Question-Relevant Sub-Knowledge Graph
Question-Relevant Literature Abstract Content
Information Retrieval based on Knowledge Graphs and LLMs

**Fig 8.**

Question:
What longitudinal pattern of IL6ST methylation was observed in relation to delirium?

Option:

A. IL6ST methylation remained constant over time.
B. IL6ST methylation consistently decreased over time in patients who developed delirium.
C. IL6ST methylation consistently increased over time in patients who developed delirium.
D. Two distinct trajectories were observed: one with low initial IL6ST methylation that increased over time, and another with high initial methylation that decreased over time.

Gold Standard Answer: D
Gold Documents : PMID36045041

PharmkGPT Performance: ✓

- Generated Answer: D
- Retrieved Documents: PMID36045041 rank3

Baseline RAG Performance: ✗

- Generated Answer: A
- Retrieved Documents: PMID36045041 not in top-10